\documentclass[10pt]{article}
\usepackage[preprint]{rlc}

\usepackage{amssymb}
\usepackage{mathtools}
\usepackage{mathrsfs}
\mathtoolsset{showonlyrefs}
\usepackage{xcolor}
\usepackage{graphicx}
\usepackage{subcaption}
\usepackage[space]{grffile}
\usepackage{url}
\usepackage{xurl}
\usepackage{rotating}
\usepackage{makecell}
\usepackage[most]{tcolorbox}
\usepackage[skip=4pt]{caption}
\usepackage{algorithm}
\usepackage{algpseudocode}
\usepackage{amsmath}
\usepackage{amsthm}
\usepackage{booktabs}
\usepackage{tabularx}
\usepackage{multirow}
\usepackage{threeparttable}
\usepackage{enumitem}
\usepackage{placeins}
\setlist[enumerate]{leftmargin=*, nosep}
\usepackage{fontawesome5}
\usepackage{colortbl}
\usepackage{needspace}

\definecolor{siiBlue}{HTML}{113E98}
\definecolor{secondary}{HTML}{51565C}
\definecolor{hairline}{HTML}{888D93}
\definecolor{tint}{HTML}{F2F4F6}
\hypersetup{colorlinks=true,linkcolor=black,citecolor=black,urlcolor=black}
\newcommand{\ommuted}[1]{\textcolor{secondary}{#1}}
\newcommand{\omauthorbreak}[1]{\par\vspace{#1}}
\newcommand{\omgithublink}[1]{%
  \href{https://github.com/#1}{\textcolor{siiBlue}{\faGithub\enspace github.com/#1}}%
}

\newcommand{\omrow}{\rowcolor{tint}}
\algrenewcommand{\algorithmiccomment}[1]{\hfill\ommuted{\footnotesize$\triangleright$ #1}}

\newtheoremstyle{omstatement}{6pt}{6pt}{\normalfont\leftskip=1em\relax}{}{\bfseries}{.}{0.5em}
  {\thmname{#1}\thmnumber{ #2}\thmnote{ \normalfont(#3)}}
\theoremstyle{omstatement}

\renewcommand{\headrulewidth}{0.45pt}
\renewcommand{\headrule}{\hbox to\headwidth{\color{hairline}\leaders\hrule height \headrulewidth\hfill}}

\makeatletter
\def\@seccntformat#1{\csname the#1\endcsname\hspace{0.75em}}
\def\section{\par\Needspace{7\baselineskip}\@startsection{section}{1}{\z@}{-2.7ex plus -.4ex minus -.2ex}
  {0.9ex plus .2ex minus .1ex}{\fontsize{13}{15.5}\selectfont\bfseries\raggedright}}
\def\subsection{\@startsection{subsection}{2}{\z@}{-2.1ex plus -.4ex minus -.2ex}
  {0.4ex plus .2ex}{\fontsize{11}{13}\selectfont\bfseries\raggedright}}

\renewenvironment{abstract}{%
  \par\vskip 12pt
  {\centering\fontsize{11}{13}\selectfont\bfseries Abstract\par}%
  \vskip 6pt\parskip=0pt\leftskip=1.9em\rightskip=1.9em\noindent\ignorespaces
}{\par\vskip 1pt}

\def\@maketitle{%
  \thispagestyle{plain}%
  \vbox{\hsize\textwidth\parskip=0pt
    \vspace*{-0.28in}%
    \noindent\begin{minipage}[c]{0.7\textwidth}
        \includegraphics[height=24pt]{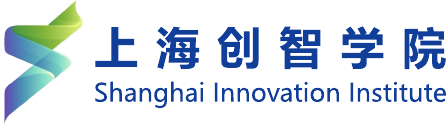}%
    \end{minipage}\hfill
    \begin{minipage}[c]{0.28\textwidth}
        \raggedleft\small\itshape\color{secondary}Preprint%
    \end{minipage}\par
    \vspace{6pt}%
    {\color{siiBlue}\hrule height 0.65pt}%
    \vspace{19pt}%
    {\centering\fontsize{18}{21.5}\selectfont\bfseries\@title\par}%
    \vspace{13pt}%
    {\centering\normalsize\@author\par}%
  }%
}
\makeatother

\newcommand{\method}{O-Machine}
\providecommand{\omrow}{}
\providecommand{\ommuted}[1]{#1}
\providecommand{\omauthorbreak}[1]{\\[#1]}
\providecommand{\omgithublink}[1]{\url{https://github.com/#1}}

\newtheorem{definition}{Definition}
\newtheorem{proposition}{Proposition}

\title{O-Machine: Asynchronous Agent Harnesses\\for Persistent Intelligence}

\author{%
  \textbf{Xiaohang Nie}$^{1,2,*}$\quad
  \textbf{Zhengxi Yu}$^{1,3,*}$\quad
  \textbf{Youling Xiang}$^{4}$\quad
  \textbf{Zihan Guo}$^{1,5}$\\[2pt]
  \textbf{Hanwen Zhu}$^{4}$\quad
  \textbf{Yuanjian Zhou}$^{1,\dagger}$\quad
  \textbf{Weinan Zhang}$^{4,\dagger}$\omauthorbreak{5pt}%
  \small $^{1}$Shanghai Innovation Institute \quad $^{2}$Harbin Institute of Technology\\[1pt]
  \small $^{3}$Tongji University \quad $^{4}$Shanghai Jiao Tong University \quad $^{5}$Sun Yat-sen University\omauthorbreak{3pt}%
  \footnotesize\ommuted{niexiaohangeric@163.com\quad\textperiodcentered\quad jake.zhou@sii.edu.cn\quad\textperiodcentered\quad wnzhang@sjtu.edu.cn}\\[1.5pt]
  \footnotesize\ommuted{$^{*}$Equal contribution\quad $^{\dagger}$Corresponding authors}\omauthorbreak{6pt}%
  \small\omgithublink{EricSanchezok/o-machine}%
}

\begin{document}

\maketitle

\begin{abstract}
As agents take on longer tasks, limited human attention favors a single persistent interface for conversation, external triggers, and background work.
A new message may ask an unrelated question or revise a task already underway.
A sequential ReAct loop delays the question, while eager execution can make the revision arrive too late.
We introduce \method{}, an asynchronous harness that lets a single agent run multiple tasks concurrently.
It runs speculative trajectories on shared snapshots, coalesces revisions while effects remain revocable, and checks semantic commutativity before commit.
Across AppWorld with InterventionBench, Gaia2, and 2,000 simulated worlds spanning 8K to 1M initial tokens, \method{} cuts quick-request latency by a factor of 11 to 18 and session API cost by 38\% to 55\% relative to queueing. It reduces cost by 16\% to 49\% relative to buffered strict optimistic concurrency control.
In simulation, the mean commit violation rate is 0.14\%, with zero uncommitted action leaks.

\end{abstract}

\section{Introduction}
\label{sec:intro}

Early language model interfaces operated at conversational timescales, returning a single response within seconds while the user waited.
Assessing agents requires distinguishing what they can accomplish from how independently they can act~\citep{morris2024levels}. Software agents now tackle repository issues~\citep{yang2024sweagent,wang2025openhands} and tasks that take human experts hours~\citep{kwa2025measuring}. Vending-Bench tests sustained operation over months of simulated time~\citep{backlund2025vendingbench}.
Human attention is scarce~\citep{simon1971designing}, and interruptions can increase stress and time pressure~\citep{mark2008cost}. Waiting for an agent can trap users in micro-waits too long to watch yet too short to leave~\citep{pu2026toolong}.
Spawning isolated threads to bypass a busy agent merely offloads task scheduling and state synchronization onto the user.
Recent work studies how agents maintain state across steps~\citep{chen2026mage} and across tasks in a persistent session~\citep{froger2026noreset}. We focus on a unified, always-on agent that fields ad hoc questions and mid-course instructions while scheduled jobs, external notifications, and delegated workflows proceed in the background.

Serving these asynchronous streams through one interface exposes a structural bottleneck in modern agent harnesses.
Within an individual task, the ReAct loop~\citep{yao2023react} provides an effective cycle of reasoning, tool invocation, and observation, yet most harnesses run only one sequential trajectory over shared history and release external effects eagerly at every step.
Classical concurrency control from databases and operating systems cannot be transplanted directly into this setting.
Whereas database transactions read discrete records, every autoregressive model step conditions on the entire conversation history, causing syntactic read-set validation~\citep{kung1981optimistic} to flag false conflicts whenever an unrelated task appends to that history.
External actions such as outbound messages or remote service writes also lack universal rollback inverses once emitted, ruling out optimistic schemes that apply mutations in place and undo them upon abort.
In mixed-initiative interaction~\citep{horvitz1999principles}, users can add, revise, or retract instructions mid-task~\citep{zou2026interruptbench}. Execution must adapt before irreversible effects escape.

Our key insight is that ReAct loops can run concurrently once model execution is separated from external effect release and conflict checks test \emph{semantic commutativity} instead of literal history matching.
Building on commutativity principles from databases and multicore systems~\citep{weihl1988commutativity,clements2013commutativity}, we introduce \method{}, an asynchronous agent harness named after Turing's oracle machine~\citep{turing1939ordinals}. The harness runs concurrent \emph{speculative trajectories} over an append-only history tape for a single persistent agent.
Each speculative trajectory executes inside an isolated \emph{trajectory sandbox} that branches from a committed history snapshot and appends steps locally, preserving key-value prefix-cache reuse~\citep{zheng2024sglang} across concurrent runs.
The sandbox stages deferrable effects while a trajectory remains speculative. A revision that coalesces during this window can withdraw pending actions and reuse the work that remains relevant.
An action that requires live execution closes this window. The trajectory takes an exclusive lease, validates its work, and holds the lease through commit.
A two-tier validator checks explicit resource conflicts and refers unresolved dependencies to a lightweight model judge. When intervening commits leave a trajectory's effects unchanged, successful validation lets it keep its cached work.
This concurrency protocol serves as the core execution engine of our open-source \method{} runtime, where external device surfaces, delegated background workers, and pluggable tool extensions share one authoritative history.

This paper makes three contributions.
\begin{itemize}[leftmargin=*, nosep, topsep=3pt, itemsep=3pt]
    \item We formulate the concurrent agent execution problem over asynchronous arrival streams, jointly modeling latency amplification, the semantic serializability of committed effects, uncommitted effect leakage, and compute cost under prefix caching.
    \item For \method{}, we prove termination and zero leakage of uncommitted effects under explicit progress assumptions, bound the expected number of inconsistent commits, and quantify the latency and retry costs of overlapping independent tasks.
    \item We evaluate \method{} on SteerBench-Work, AppWorld, Gaia2, and 2,000 simulated worlds. On AppWorld with InterventionBench, \method{} cuts rebases from 1.42 to 0.14 per episode compared with buffered strict OCC. Both achieve a median quick-query latency of about 25s. With concurrent writers in AppWorld, \method{} passes 86 of 87 matched worlds.
\end{itemize}

\section{Background and Motivation}
\label{sec:motivation}

\subsection{Agent Harnesses}
\label{sec:background}

At each ReAct step, the agent harness assembles the model's context, dispatches tool calls, and records model outputs and tool observations in the conversation history~\citep{yao2023react,yang2024sweagent,wang2025openhands}. Some calls also change the world outside the harness.

Formally, we model agent execution over physical time $t \in \mathbb{R}_{\ge 0}$ using an event space $\mathcal{E}$ and an external effect space $\mathcal{A}$.
The space $\mathcal{E}$ contains atomic history records, including incoming inputs $\mathcal{X} \subseteq \mathcal{E}$, model outputs, and tool observations, whereas $\mathcal{A}$ contains irreversible actions visible outside the harness, such as user replies, file writes, and remote service updates.
Incoming arrivals, spanning live user messages, external triggers, and background task updates, form an asynchronous stream $\{(x_i, t_i)\}_{i=1}^{N}$ with $N\ge1$, $x_i \in \mathcal{X}$, and $0 \le t_1 \le \dots \le t_N$.
Each model invocation is an operator $\mathcal{O}$ mapping a context sequence $\mathcal{H} \in \mathcal{E}^*$ to a model output $y \in \mathcal{E}$ and a sequence of proposed actions $a \in \mathcal{A}^*$ with latency $\tau > 0$ and compute cost $c$.
Under prefix-caching inference engines~\citep{zheng2024sglang}, splitting $\mathcal{H} = \mathcal{H}_{\text{pre}} \mathbin{\Vert} \mathcal{H}_{\text{suf}}$ into its cached prefix and uncached suffix gives
\begin{equation}
\label{eq:oracle_cost}
\mathcal{O}(\mathcal{H}) \xrightarrow{\;\tau,\; c\;} (y,\; a), \qquad
c(\mathcal{H}, y) = \gamma\,\ell(\mathcal{H}_{\text{pre}}) + \ell(\mathcal{H}_{\text{suf}}) + \omega\,\ell(y),
\end{equation}
where $\ell(\cdot)$ measures token length, $\gamma \in (0, 1]$ is the prefix-cache discount factor, and $\omega > 0$ weights output tokens relative to uncached inputs.
The next step reads $y$ and the resulting tool observations and receipts $o\in\mathcal E^*$ as part of its input.
We write $\mathcal{O}^*(\mathcal{H})$ for a run to termination and $\sigma(\mathcal{O}^*(\mathcal{H}))\in\mathcal A^*$ for its external actions in execution order. Each occurrence has a unique ID, so two sends of the same text count twice. We write $\operatorname{ids}(S)$ for the set of occurrence IDs in a sequence $S$, and $()$ for the empty sequence.
Each step in~\eqref{eq:oracle_cost} conditions on the entire prefix $\mathcal{H}$. Prefix caching discounts repeated context reads by $\gamma$, whereas discarding late-stage generation forfeits output tokens weighted by $\omega$.

\begin{figure}[ht!]
\centering
\includegraphics[width=\linewidth]{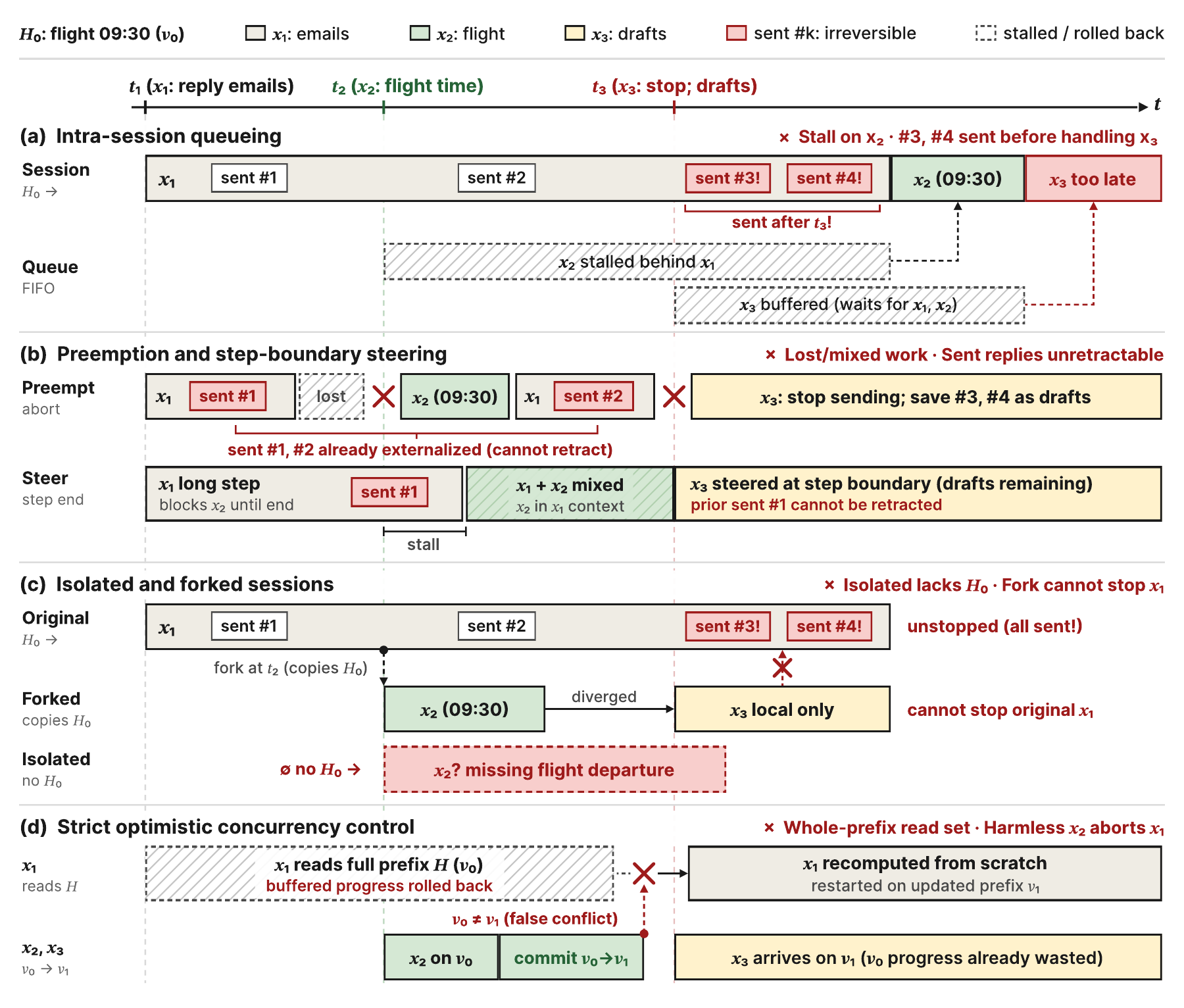}
\caption{Execution timelines of existing concurrency strategies on $\{(x_1, t_1), (x_2, t_2), (x_3, t_3)\}$, showing head-of-line blocking, eager external effects, cross-session divergence, and false-conflict rollbacks.}
\label{fig:motivating_example}
\end{figure}

\subsection{Motivating Example}
\label{sec:motivating_example}

Consider a persistent agent whose initial history $\mathcal{H}_0 \in \mathcal{E}^*$ records the departure time of the user's flight tomorrow.
At $t_1$, the user submits an input $x_1$ asking the agent to go through a batch of unread emails and send a reply to each one.
Under eager execution, this task sends replies incrementally, making each sent message irreversible.
Before $x_1$ finishes, the user sends an orthogonal input $x_2$ at $t_2$ asking when tomorrow's flight departs.
The answer takes one brief step using $\mathcal H_0$ and leaves the email replies unchanged.
At $t_3$, while $x_1$ is still running, the user sends $x_3$ asking the agent to save all replies as drafts for review. By then an eager agent has already sent several replies.
Figure~\ref{fig:motivating_example} traces how the following strategies handle these arrivals.

\textbf{Intra-session queueing.}\hspace{0.5em}Serializing inputs preserves a single context, but couples responsiveness to the longest active task.
Queueing stalls $x_2$ behind $x_1$ via head-of-line blocking, while $x_1$ sends every remaining reply before $x_3$ runs.

\textbf{Preemption and step-boundary steering.}\hspace{0.5em}Interrupting $x_1$ reduces waiting at the cost of discarded work under preemption, or long-step stalls and context mixing under step-boundary steering.
Because external effects are emitted eagerly, neither mechanism can retract replies already sent before $t_3$.

\textbf{Isolated and forked sessions.}\hspace{0.5em}Parallel sessions avoid single-loop blocking, but break shared state and cross-input control.
An isolated session lacks the prior context $\mathcal{H}_0$ needed for $x_2$, whereas a diverged fork cannot observe or stop $x_1$ upon $x_3$.

\textbf{Strict optimistic concurrency control.}\hspace{0.5em}Optimistic concurrency control, or OCC~\citep{kung1981optimistic}, supports concurrent execution over a shared prefix, but breaks under whole-prefix reads.
Because every step of $\mathcal{O}$ reads the full prefix $\mathcal{H}$, committing harmless $x_2$ invalidates $x_1$'s read set and triggers a false-conflict rollback.

The flight query should finish independently. The revision must reach the email task before any reply is sent.

\subsection{Problem Formulation}
\label{sec:problem_formulation}

Starting from an initial history $\mathcal{H}_0 \in \mathcal{E}^*$, an agent harness $R$ processes the arrival stream $\{(x_i, t_i)\}_{i=1}^{N}$ into $M$ commits $\{(X_m, \Delta_m, \sigma_m)\}_{m=1}^{M}$ taking effect at times $t_1^{\text{commit}} \le \dots \le t_M^{\text{commit}}$.
Commit $m$ processes a non-empty input batch $X_m \in \mathcal{X}^+$, appends events $\Delta_m \in \mathcal{E}^*$ to form $\mathcal{H}_m = \mathcal{H}_{m-1} \mathbin{\Vert} \Delta_m$, and records the batch's external effects $\sigma_m \in \mathcal{A}^*$, including any released earlier.
Multi-input batches allow concurrent inputs such as $x_1$ and $x_3$ to coalesce.
Each input $x_i$ belongs to exactly one batch $X_m$, ordered by arrival index within $X_m$, which assigns $x_i$ a unique effective completion time $t_i^{\text{eff}} = t_m^{\text{commit}} \ge t_i$.
Let $\mathcal{W}_R$ collect the IDs of all actions released during the run. We call an action \emph{leaked} if it belongs to no commit at termination. An action can belong to a commit even when a later instruction supersedes its original intent.

The sequential reference for batch $X_m$ starts from the committed prefix $\mathcal H_{m-1}$ and its external snapshot, before any early release by that batch. Semantic equivalence $\approx$ allows differences in phrasing and IDs while preserving action multiplicity and any consequential ordering.
Following the serializability principle~\citep{papadimitriou1979serializability}, the external effects of commit $m$ are \emph{semantically serializable} if $\sigma_m \approx \sigma(\mathcal{O}^*(\mathcal{H}_{m-1} \mathbin{\Vert} X_m))$. Comparisons use the same sequential reference for each history and batch throughout a run.
Let $\tau_i$ and $C_{\text{ideal}}(x_i)$ denote the standalone latency and compute cost of $x_i$ in a contention-free sequential run, and let $C_{\text{total}}(R)$ denote the total compute cost incurred by $R$, including discarded work, retries, and control overhead.
We evaluate a harness $R$ with four metrics in~\eqref{eq:metrics_row1} and~\eqref{eq:metrics_row2}, measuring mean latency amplification $\rho(R)$, semantic serializability violation rate $\varepsilon_{\text{incons}}(R)$, uncommitted effect leakage $\mathcal{A}_{\text{leak}}(R)$, and compute cost amplification $\eta(R)$.
\begin{align}
\rho(R) &= \frac{1}{N}\sum_{i=1}^{N}\frac{t_i^{\text{eff}} - t_i}{\tau_i}, &
\varepsilon_{\text{incons}}(R) &= \frac{1}{M}\sum_{m=1}^{M}\mathbb{I}\!\left[\sigma_m \not\approx \sigma\!\bigl(\mathcal{O}^*(\mathcal{H}_{m-1}\mathbin{\Vert} X_m)\bigr)\right], \label{eq:metrics_row1}\\
\mathcal{A}_{\text{leak}}(R) &= \mathcal{W}_R \setminus \bigcup_{m=1}^{M}\operatorname{ids}(\sigma_m), &
\eta(R) &= \frac{C_{\text{total}}(R)}{\sum_{i=1}^{N} C_{\text{ideal}}(x_i)}. \label{eq:metrics_row2}
\end{align}
Given a consistency tolerance $\bar{\varepsilon} \ge 0$ and a compute budget $\bar{\eta} \ge 1$, the \emph{concurrent agent execution} problem seeks a harness $R$ solving
\begin{equation}
\label{eq:problem_objective}
\min_{R} \; \rho(R) \qquad \text{s.t.} \qquad \varepsilon_{\text{incons}}(R) \le \bar{\varepsilon}, \quad \mathcal{A}_{\text{leak}}(R) = \varnothing, \quad \eta(R) \le \bar{\eta}, \quad \forall i,\; t_i^{\text{eff}} < \infty.
\end{equation}
Meeting~\eqref{eq:problem_objective} requires the harness to decide when to release effects and when a change to the shared prefix warrants recomputation.

\section{Method}
\label{sec:method}

\begin{figure}[ht!]
\centering
\includegraphics[width=0.94\linewidth]{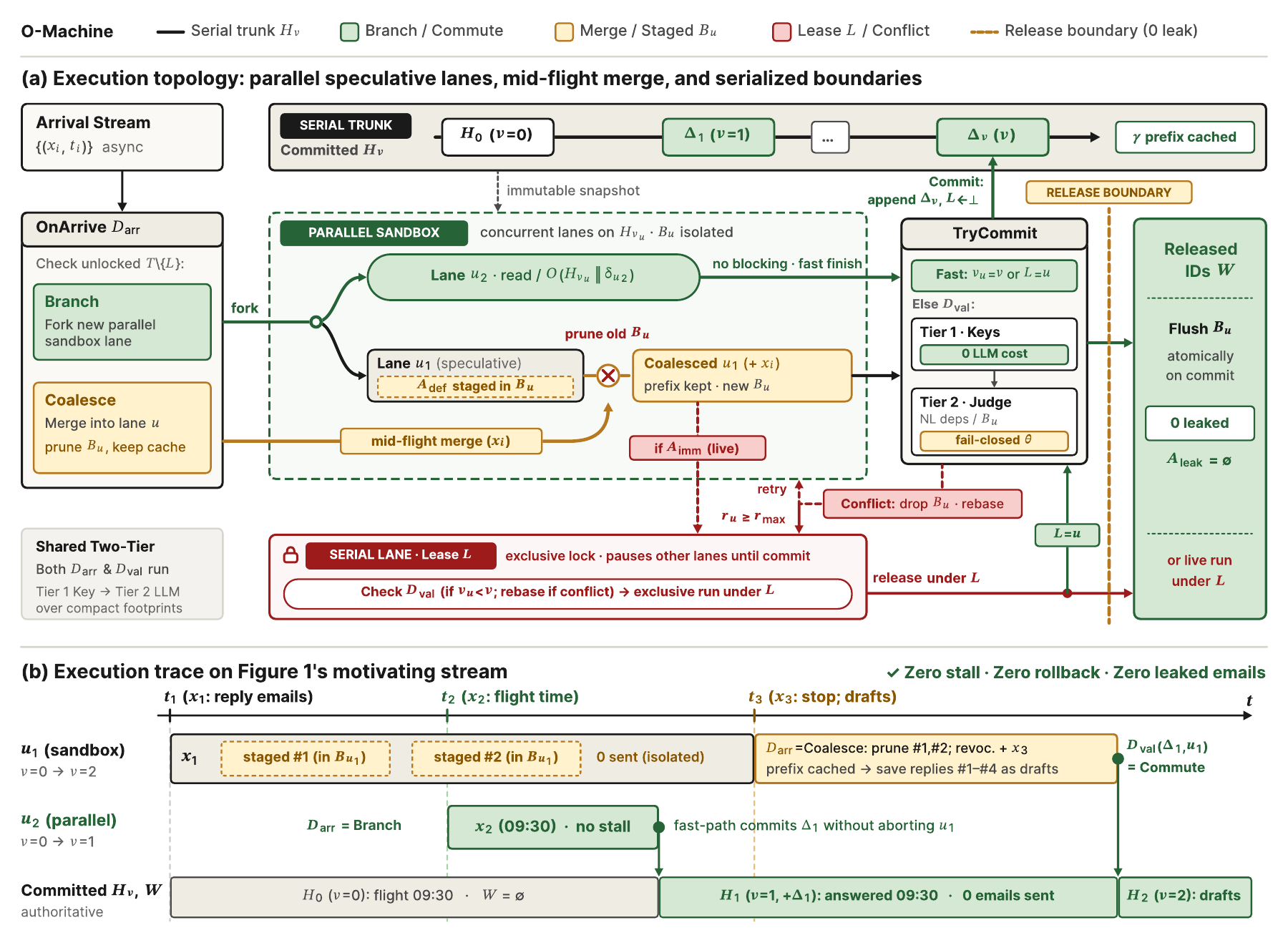}
\caption{(a) Parallel sandboxes, revision coalescing, and validation at commit or at an exclusive lease barrier. (b) On the stream in Figure~\ref{fig:motivating_example}, the flight query incurs no queueing behind the email task. A revision reaches the speculative branch before any email is sent.}
\label{fig:architecture}
\end{figure}

Figure~\ref{fig:architecture} shows how \method{} schedules concurrent work on a shared history. Each trajectory can reuse a cached prefix, accept revisions while speculative, and commit after checking the effect of intervening updates.

\subsection{Trajectory Sandbox}
\label{sec:staged_trajectories}

At version $v$, the harness tracks the committed history $\mathcal{H}_v$, active trajectories $\mathcal{T}$, released action IDs $\mathcal{W}$, and an exclusive lease $L \in \mathcal{T}\cup\{\bot\}$, where $\bot$ means free.
Each trajectory $u$ stores $(X_u,v_u,\delta_u,B_u,r_u)$, its arrival-ordered batch, snapshot version $v_u\le v$, local event sequence, ordered effect buffer, and rebase count.
A step evaluates $\mathcal{O}(\mathcal{H}_{v_u}\mathbin{\Vert}\delta_u)$. Within an attempt the snapshot is fixed and each step appends its output $y$ and observations $o$ to $\delta_u$, preserving the cached prefix~\citep{zheng2024sglang}.

\textbf{Reads and staging.}\hspace{0.5em}The model assumes that speculative reads observe the external state at $v_u$ plus the branch's own writes. Read-only calls have $a=()$. For a live read, the adapter must verify the observed version against the snapshot before using the result. On a mismatch it must retrieve the snapshot value. Reads without either guarantee fall outside this speculative model.
The harness partitions effects into $\mathcal{A}_{\text{def}}\sqcup\mathcal{A}_{\text{imm}}=\mathcal A$. It stages deferrable writes in a private copy-on-write view and returns local receipts for pending outbound actions.

\textbf{Release and revocation.}\hspace{0.5em}A revision can withdraw staged actions while its target is speculative. Acquiring $L$ closes this window. At the first immediate action, the holder checks any intervening commits and either rebases under $L$ or releases the pending buffer together with the live action.
The holder retains $L$ until commit. $B_u$ records all surviving actions in order, including those already released. $\operatorname{release}(\mathcal W,S)$ executes $S$ in order, skipping IDs already in $\mathcal W$, and returns $\mathcal W\cup\operatorname{ids}(S)$. At termination, $\mathcal W=\mathcal W_R$.

\subsection{Commutativity Checking}
\label{sec:commutativity_predicates}

Inspired by commutativity-based concurrency control~\citep{weihl1988commutativity,clements2013commutativity}, we allow a finished trajectory to commit onto an updated history whenever intervening commits leave its external effects semantically unchanged.
For a trajectory $u$ anchored at snapshot version $v_u \le v$, let $\Delta_{v_u:v} = \Delta_{v_u+1} \mathbin{\Vert} \dots \mathbin{\Vert} \Delta_v$ denote the committed suffix accumulated since $v_u$, empty when $v_u = v$.

\begin{definition}[Prefix-Level Semantic Commutativity]
\label{def:commutativity}
A committed suffix $\Delta_{v_u:v} \in \mathcal{E}^*$ semantically commutes with a trajectory $u$, written $\Delta_{v_u:v} \perp u$, if
\begin{equation}
\label{eq:semantic_commutativity}
\sigma\!\bigl(\mathcal{O}^*(\mathcal{H}_{v_u} \mathbin{\Vert} \Delta_{v_u:v} \mathbin{\Vert} X_u)\bigr) \;\approx\; \sigma\!\bigl(\mathcal{O}^*(\mathcal{H}_{v_u} \mathbin{\Vert} X_u)\bigr).
\end{equation}
\end{definition}

This test concerns the entire suffix. If $B_u$ is equivalent to the sequential output on $\mathcal{H}_{v_u}$, transitivity of $\approx$ makes it valid on $\mathcal{H}_v$ whenever $\Delta_{v_u:v}\perp u$. This premise matters for a revised batch, whose local execution can reuse work done before the revision arrived.

On arrival, $\mathcal{D}_{\text{arr}}(x,u)$ decides whether to run $x$ separately (\textsc{Branch}) or combine it with $u$ (\textsc{Coalesce}). At a barrier or commit, $\mathcal{D}_{\text{val}}(\Delta_{v_u:v},u)$ estimates~\eqref{eq:semantic_commutativity}, returning \textsc{Commute} or \textsc{Conflict}.
Both use a compact footprint $F_u=(X_u,R_u^{\text{res}},W_u^{\text{res}},\operatorname{headers}(B_u))$ with resource read and write keys and action headers. The merged suffix footprint $F_\Delta$ includes its write keys $W_\Delta^{\text{res}}$. At an early barrier, $F_u$ already includes the current step's keys and proposed actions. The validator predicts whether the suffix changes any effect of the batch, including those of steps yet to run. We denote check latency and cost by $\tau_{\text{chk}}$ and $c_{\text{chk}}$.

\textbf{Tier 1 structural filter.}\hspace{0.5em}Validation returns $\textsc{Conflict}$ on explicit overlap $W_\Delta^{\text{res}}\cap(R_u^{\text{res}}\cup W_u^{\text{res}})\ne\varnothing$ and $\textsc{Commute}$ for a read-only suffix certified to leave the task and its inputs unchanged. On arrival, a known read--write or write--write overlap selects $\textsc{Coalesce}$. These checks incur no model cost. Unresolved pairs, including free-text arrivals without keys, pass to Tier~2.

\textbf{Tier 2 semantic judge.}\hspace{0.5em}A lightweight model scores dependencies from $(x,F_u)$ or $(F_\Delta,F_u)$, such as a request to cancel buffered sends or a change in user preferences. An arrival score above $\theta_{\text{arr}}$ triggers \textsc{Coalesce}. A validation score above $\theta_{\text{val}}$ triggers \textsc{Conflict}. At or below the respective thresholds, the decisions are \textsc{Branch} and \textsc{Commute}.

\subsection{Execution Protocol}
\label{sec:protocol_reconciliation}

In Algorithm~\ref{alg:staged_commute}, state transitions are atomic and model calls run concurrently. A step proposes actions before the harness releases them. Preemption invalidates outstanding results from the interrupted attempt. Validation and its decision share a serialization point, so the checked suffix cannot change before the decision takes effect.

\begin{algorithm}[t]
\caption{Concurrent Agent Execution Protocol}
\label{alg:staged_commute}
\begin{algorithmic}[1]
\State \textbf{Init} $(\mathcal{H}_v, v, \mathcal{T}, \mathcal{W}, L) \gets (\mathcal{H}_0, 0, \varnothing, \varnothing, \bot)$
\Procedure{OnArrive}{$x_i, t_i$}
    \State $U_{\text{conf}} \gets \{u \in \mathcal{T} \setminus \{L\} \mid \mathcal{D}_{\text{arr}}(x_i, u) = \textsc{Coalesce}\}$
    \If{$U_{\text{conf}} = \varnothing$}
        \State $\mathcal{T} \gets \mathcal{T} \cup \{\bigl((x_i), v, (x_i), (), 0\bigr)\}$ \Comment{Dispatch speculative trajectory}
    \ElsIf{$U_{\text{conf}} = \{u\}$}
        \State Preempt $u$ and invalidate its outstanding step
        \State $X_u\gets X_u\mathbin{\Vert}x_i$, \quad $(\delta_u,B_u)\gets\operatorname{revise}(\delta_u,B_u,x_i)$
    \Else
        \State Merge targets and $x_i$ in arrival order into $X_u$. $\mathcal{T} \gets (\mathcal{T} \setminus U_{\text{conf}}) \cup \{(X_u, v, X_u, (), 0)\}$
    \EndIf
\EndProcedure
\Procedure{OnStep}{$u$}
    \State Wait until $L\in\{\bot,u\}$. If $\delta_u=X_u$, set $v_u\gets v$ \Comment{Sync before first step}
    \State $(y, a) \gets \mathcal{O}(\mathcal{H}_{v_u} \mathbin{\Vert} \delta_u)$
    \State Record the step's resource keys and set $B_u \gets B_u \mathbin{\Vert} a$ \Comment{Include proposals in $F_u$}
    \If{$a$ contains an action in $\mathcal{A}_{\text{imm}}$} \Comment{Early barrier}
        \If{$L \neq u$}
            \State Wait until $L = \bot$ and set $L \gets u$
            \If{$v_u < v$ \textbf{and} $\mathcal{D}_{\text{val}}(\Delta_{v_u:v}, u) = \textsc{Conflict}$}
                \State $(v_u, \delta_u, B_u, r_u) \gets (v, X_u, (), r_u + 1)$.\quad \textbf{return}
            \EndIf
        \EndIf
        \State $\mathcal{W} \gets \operatorname{release}(\mathcal W,B_u)$ \Comment{Release under the lease}
    \EndIf
    \State $\delta_u \gets \delta_u\mathbin{\Vert} y\mathbin{\Vert} o$ \Comment{Append output and tool observations}
    \If{$u$ terminated}
        \State \Call{TryCommit}{$u$}
    \EndIf
\EndProcedure
\Procedure{TryCommit}{$u$}
    \State Wait until $L \in \{\bot, u\}$
    \If{$L = u$ \textbf{or} $v_u = v$ \textbf{or} $\mathcal{D}_{\text{val}}(\Delta_{v_u:v}, u) = \textsc{Commute}$}
        \State $v\gets v+1$, \quad $(X_v,\Delta_v,\sigma_v)\gets(X_u,\operatorname{strip}(\delta_u),B_u)$
        \State $\mathcal{H}_v\gets\mathcal{H}_{v-1}\mathbin{\Vert}\Delta_v$, \quad $\mathcal W\gets\operatorname{release}(\mathcal W,\sigma_v)$
        \State $\mathcal{T}\gets\mathcal{T}\setminus\{u\}$. If $L=u$, set $L\gets\bot$
    \Else
        \State $(v_u, \delta_u, B_u, r_u) \gets (v, X_u, (), r_u + 1)$.\quad If $r_u \ge r_{\max}$ set $L \gets u$ \Comment{Prevent starvation}
    \EndIf
\EndProcedure
\end{algorithmic}
\end{algorithm}

\textsc{OnArrive} checks unlocked trajectories in parallel. For a single target, $\operatorname{revise}$ prunes superseded actions and their dependent writes from $B_u$ and restores the private view from the snapshot and surviving writes. It appends a note invalidating dependent receipts and observations, followed by the new input. At commit, $\operatorname{strip}$ removes these invalidated records and the transient note.
A branch that passes the early check holds $L$ through commit, so the checked suffix stays fixed. After $r_{\max}$ failed commit checks, a branch also takes $L$ to finish its retry without interruption.

\FloatBarrier
\textbf{Example.}\hspace{0.5em}In Figure~\ref{fig:architecture}b, $u_1$ stages the email replies while $u_2$ answers the flight query and commits $\Delta_1$. At $t_3$, $u_1$ is still speculative. The arrival classifier coalesces $x_3$ into $X_{u_1}=(x_1,x_3)$, withdrawing pending sends while retaining the draft text. Since $\Delta_1$ leaves the drafts unchanged, successful validation lets $u_1$ save them without recomputing the replies.

If the email service requires an immediate send, the first such action takes the lease before release. A subsequent request to switch to drafts then forms part of a later batch. The sends still belong to the email task's commit, even if the revision arrived before that commit completed.

\section{Theoretical Analysis}
\label{sec:analysis}

All results use the execution model in Section~\ref{sec:method}. Proofs appear in Appendix~\ref{app:proofs}.

\subsection{Safety and Liveness}
\label{sec:analysis_safety}

\begin{proposition}
\label{prop:safety_liveness}
For a finite stream and an integer retry cap $r_{\max}\ge1$, assume fair scheduling and finite call and transition times. Assume each reachable batch or continuation terminates if run uninterrupted on a fixed snapshot, including after a merge or rebase. Then Algorithm~\ref{alg:staged_commute} ensures $\mathcal A_{\text{leak}}(R)=\varnothing$ and $t_i^{\text{eff}}<\infty$ for all $i$.
\end{proposition}

Every released action belongs to a batch that eventually commits, regardless of classifier accuracy. A later cancellation cannot retract a lease holder's actions.

\subsection{Consistency Bounds}
\label{sec:analysis_consistency}

\begin{proposition}[Inconsistent commits]
\label{prop:consistency}
Under Proposition~\ref{prop:safety_liveness}'s assumptions, suppose that whenever $\Delta_{v_u:v}\perp u$, the completed buffer satisfies $B_u\approx\sigma(\mathcal O^*(\mathcal H_{v_u}\mathbin{\Vert}X_u))$, including for revised batches. At each validation, including early barriers, given the prior execution history $\mathcal F$ and a noncommuting suffix, assume
\[
\Pr\!\left[\mathcal D_{\text{val}}(\Delta_{v_u:v},u)=\textsc{Commute}\mid\mathcal F,\,\Delta_{v_u:v}\not\perp u\right]\le p_{\text{fn}}.
\]
Let $Q_{\text{val}}$ count validation calls. The expected number of inconsistent commits satisfies
\[
\mathbb E[M\varepsilon_{\text{incons}}(R)]\le p_{\text{fn}}\mathbb E[Q_{\text{val}}]\le r_{\max}p_{\text{fn}}N.
\]
Without coalescing, $M=N$ and $\mathbb E[\varepsilon_{\text{incons}}(R)]\le r_{\max}p_{\text{fn}}$. If $p_{\text{fn}}=0$, the violation rate vanishes almost surely even with coalescing.
\end{proposition}

A missed conflict risks inconsistency. A false conflict costs both time and compute. With coalescing, $M$ can vary across runs, so the count bound alone gives no corresponding rate bound of $r_{\max}p_{\text{fn}}$.

\subsection{Efficiency Separation}
\label{sec:analysis_efficiency}

\begin{proposition}
\label{prop:efficiency}
A long task $x_1$ starts at $t_1=0$ on $\mathcal H_0$. Each attempt takes time $\tau_1$ and costs $C_1$. Brief inputs $x_{k+1}$ arrive at $t_{k+1}=kh$ for $1\le k\le K$, each taking $\tau_s$ and costing $C_s$, with $K\ge1$, $\tau_s+\tau_{\text{chk}}<h$ and $Kh+\tau_s+\tau_{\text{chk}}<\tau_1$. No action is immediate.
Assume the complete suffix of brief commits satisfies $\Delta_{0:K}\perp u_1$ for the original long trajectory $u_1$.
Strict OCC and Algorithm~\ref{alg:staged_commute} classify brief arrivals as \textsc{Branch}. Each arrival check and semantic validation takes $\tau_{\text{chk}}$ and costs $c_{\text{chk}}$. Tasks run as soon as eligible, with zero scheduling and version-check overhead. Algorithm~\ref{alg:staged_commute} rejects this suffix with probability at most $p_{\text{fp}}$.
\begin{enumerate}[leftmargin=2.25em]
    \item Intra-session queueing suffers $\rho(R_{\text{queue}}) \ge \frac{K}{K+1}\frac{\tau_1 - \frac{K+1}{2}h}{\tau_s}$, reaching $\Omega(\tau_1 / \tau_s)$ at $h = \frac{\tau_1}{K+1}$.
    \item Buffered strict OCC aborts $x_1$ once, giving $t_1^{\text{eff}}=2\tau_1$ and $\eta(R_{\text{occ}})=1+\frac{C_1+Kc_{\text{chk}}}{C_1+KC_s}$.
    \item Algorithm~\ref{alg:staged_commute} achieves
    \begin{equation}
    \label{eq:sce_bounds}
    \mathbb{E}\bigl[\rho(R_{\text{alg}})\bigr] \;\le\; 1 + \frac{\tau_{\text{chk}}}{\tau_s} + \frac{p_{\text{fp}}}{K + 1},
    \qquad
    \mathbb{E}\bigl[\eta(R_{\text{alg}})\bigr] \;\le\; 1 + \frac{p_{\text{fp}} C_1 + (K + 1)\,c_{\text{chk}}}{C_1 + K C_s}.
    \end{equation}
\end{enumerate}
\end{proposition}

Pairwise commutativity alone would allow a genuine conflict caused by several updates jointly. Under the full suffix assumption,~\eqref{eq:sce_bounds} removes the queueing term proportional to $\tau_1/\tau_s$ and bounds expected long-task recomputation by $p_{\text{fp}}C_1$.

\section{Evaluation}
\label{sec:evaluation}

We evaluate \method{} through discrete-event simulation and agent benchmarks over matched asynchronous arrival streams.
Simulation sweeps history lengths, traffic rates, and contention boundaries. Benchmarks test natural-language conflict judging, stateful tool execution, and prefix caching.

\subsection{Experimental Setup}
\label{sec:eval_setup}

\textbf{Discrete-event simulator.}\hspace{0.5em}Each trial replays the same arrival stream across strategies under common random numbers.
Arrivals follow a bursty Weibull process drawing correlated tool counts $n_i$, step reasoning times, tool delays, and writes split between $\mathcal{A}_{\text{def}}$ and $\mathcal{A}_{\text{imm}}$.
External resources lie on $\mathbb{S}^{15}$ and evolve via a variant of the Pitman--Yor process~\citep{pitman1997two} with exponentially decaying recency weights, while active tasks trigger revisions that invalidate a fraction $\beta \in (0, 1]$ of prior work.
A prefix-cache tree tracks the cached prefix for the token cost in~\eqref{eq:oracle_cost}. Step latency combines prefill, decoding, and tool execution times. A noisy Tier~2 judge scores synthetic dependency labels at a target boundary accuracy.

\textbf{Agent benchmarks.}\hspace{0.5em}SteerBench-Work~\citep{serdar2026steerbench} calibrates Tier~2 conflict judging at action boundaries.
AppWorld~\citep{trivedi2024appworld} with InterventionBench~\citep{lee2026interventionbench} tests stateful SQLite workflows under Add, Cancel, Drop, and Swap revisions.
Gaia2~\citep{froger2026gaia2} tests asynchronous multi-step tasks across its adaptability, execution, search, and time splits.
All strategies share the Stirrup harness~\citep{artificialanalysis2025stirrup} with identical step logic, prompts, tool schemas, and arrival schedules.
On AppWorld, a staged tool proxy routes read-only tools to snapshots, $\mathcal{A}_{\text{def}}$ writes to copy-on-write SQLite and an outbox, and $\mathcal{A}_{\text{imm}}$ actions through exclusive leases.
In the main AppWorld and Gaia2 experiments, a primary task overlaps with orthogonal read-only queries and a mid-flight intervention. A post-commit probe measures cross-turn prefix-cache rebuild.
We also construct six multi-writer workloads in 90 AppWorld environments (Appendix~\ref{app:multi_writer}).

\textbf{Experimental configurations.}\hspace{0.5em}Simulation runs 500 canonical mixed-stream trials and a 2,000-world Latin-hypercube ensemble~\citep{mckay1979comparison} across 17 parameters spanning 8K to 1M initial tokens, 1s to 600s step reasoning, 0.2s to 3000s tool delays, and 1s to 10s judge delays. Appendix~\ref{app:sim_params} lists all distributions, label rules, and token rates.
Benchmark runs query DeepSeek-V4.1-Flash-1214~\citep{deepseekai2026deepseekv41flash} on vLLM~\citep{kwon2023vllm} with 1M context, native tool calls, and billing from reported cached and reasoning tokens.
We make 212 judge calls on all 106 SteerBench-Work tasks at low and max reasoning effort. The 6,508 completed episodes comprise 5,397 main benchmark runs on AppWorld and Gaia2, 394 AppWorld ablation runs, and 717 multi-writer runs.
Both testbeds default to $\theta_{\text{val}} = 0.15$, $\theta_{\text{arr}} = 0.80$, and retry cap $r_{\max} = 2$.

\textbf{Baselines.}\hspace{0.5em}Table~\ref{tab:specializations} lists the strategies for simulation and the main benchmarks, including buffered strict OCC~\citep{kung1981optimistic}.
Forked sessions run in simulation, while read-only fast-path runs on the benchmarks by branching read-only queries over snapshots and serializing writes without staging.

\begin{table}[ht!]
\centering
\caption{Concurrency strategies on a unified harness interface. Free-text arrivals lack explicit resource keys, so both buffered strategies share the same Tier~2 arrival check.}
\label{tab:specializations}
\small
\setlength{\tabcolsep}{5pt}
\renewcommand{\arraystretch}{1.12}
\begin{tabularx}{\textwidth}{>{\raggedright\arraybackslash}Xcccl}
\toprule
\textbf{Strategy} & \textbf{Active Set} & \textbf{Staged Actions} & \textbf{Arrival Handling} & \textbf{Commit Validation} \\
\midrule
Intra-session queueing & $|\mathcal{T}| \le 1$ & $\varnothing$ & Queue until $\mathcal{T} = \varnothing$ & $v_u = v$ holds \\
Preemption & $|\mathcal{T}| \le 1$ & $\varnothing$ & Abort and restart & $v_u = v$ holds \\
Step-boundary steering & $|\mathcal{T}| \le 1$ & $\varnothing$ & $\mathcal{D}_{\text{arr}} \equiv \textsc{Coalesce}$ & $v_u = v$ holds \\
\midrule
Forked sessions & No cap & $\varnothing$ & Always branch & Always accept \\
Read-only fast-path & 1 write + RO & $\varnothing$ & Branch RO, queue writes & Serial writes \\
Buffered strict OCC & No cap & $\mathcal{A}_{\text{def}}$ & Tier~2 $\mathcal{D}_{\text{arr}}$ & Rebase if $v_u < v$ \\
\midrule
\omrow \textbf{\method{}} & No cap & $\mathcal{A}_{\text{def}}$ & Tier~2 $\mathcal{D}_{\text{arr}}$ & Two-tier $\mathcal{D}_{\text{val}}$ \\
\bottomrule
\end{tabularx}
\end{table}

\textbf{Evaluation metrics.}\hspace{0.5em}On the main benchmarks, unit tests score the main task (Task Pass), individual quick queries (Quick Acc.), and both together (Joint Pass). We report results for each strategy's completed runs and for the matched tasks that all strategies finish without timeout.
We break session API cost into execution, post-merge cache rebuild, aborted compute, conflict rebases, and validation.
On AppWorld with InterventionBench, SQLite state diffs identify uncommitted branch writes and superseded writes executed after a delayed cancellation. We report their combined count per episode. A final state that contradicts the revised intent counts as a state violation.
In simulation, a quick request is either a non-revision with $n_i \le 1$ or a full cancellation. Extra wait averages $\max\{0, t_i^{\text{eff}} - t_i - \tau_i\}$ across all arrivals, and wasted spend measures excess over standalone costs.
We count uncommitted actions by occurrence ID in~\eqref{eq:metrics_row2}. Our violation estimate $\widehat{\varepsilon}_{\text{incons}}$ for~\eqref{eq:metrics_row1} is the fraction of commits with stale read or write versions or unpruned superseded actions.

\subsection{Main Results}
\label{sec:eval_main}

\begin{table}[t]
\centering
\caption{Matched tasks completed by all six strategies at max reasoning effort. Write counts are per episode.}
\label{tab:bench_main}
\footnotesize
\setlength{\tabcolsep}{3.2pt}
\renewcommand{\arraystretch}{1.12}
\begin{tabularx}{\textwidth}{Xccccccc}
\toprule
\textbf{Strategy} & \makecell{\textbf{Quick}\\\textbf{P50 $\downarrow$}} & \makecell{\textbf{Task}\\\textbf{Pass $\uparrow$}} & \makecell{\textbf{Quick}\\\textbf{Acc. $\uparrow$}} & \makecell{\textbf{Joint}\\\textbf{Pass $\uparrow$}} & \makecell{\textbf{Uncommitted}\\\textbf{or Superseded}\\\textbf{Writes $\downarrow$}} & \makecell{\textbf{Rebase}\\\textbf{/ Ep. $\downarrow$}} & \makecell{\textbf{Session}\\\textbf{Cost $\downarrow$}} \\
\midrule
\multicolumn{8}{l}{\textit{AppWorld with InterventionBench, max effort, 771 matched tasks}} \\
Intra-session queueing & 295.4s & 27.5\% & 94.8\% & 25.8\% & 0.49 & 0.00 & \$0.198 \\
Step-boundary steering & 188.4s & 36.7\% & 57.7\% & 13.6\% & 0.00 & 0.00 & \textbf{\$0.073} \\
Preemption & \textbf{15.6s} & 41.1\% & 93.5\% & 28.1\% & 0.00 & 0.00 & \$0.121 \\
Read-only fast-path & 24.8s & 40.1\% & \textbf{99.9\%} & 40.1\% & 0.00 & 0.00 & \$0.086 \\
Buffered strict OCC & 24.8s & \textbf{42.7\%} & \textbf{99.9\%} & \textbf{42.5\%} & 0.01 & 1.42 & \$0.184 \\
\omrow \textbf{\method{}} & 24.9s & 41.9\% & 99.8\% & 41.5\% & 0.00 & 0.14 & \$0.117 \\
\midrule
\multicolumn{8}{l}{\textit{Gaia2, max effort, 72 matched tasks}} \\
Intra-session queueing & 436.5s & \textbf{25.0\%} & 82.6\% & \textbf{20.8\%} & 0.00 & 0.00 & \$0.228 \\
Step-boundary steering & 310.4s & 9.7\% & 57.6\% & 5.6\% & 0.00 & 0.00 & \textbf{\$0.094} \\
Preemption & \textbf{17.7s} & 12.5\% & 95.8\% & 11.1\% & 0.00 & 0.00 & \$0.142 \\
Read-only fast-path & 23.5s & 15.3\% & \textbf{100.0\%} & 15.3\% & 0.00 & 0.00 & \$0.099 \\
Buffered strict OCC & 24.3s & 11.1\% & \textbf{100.0\%} & 11.1\% & 0.00 & 1.17 & \$0.199 \\
\omrow \textbf{\method{}} & 24.2s & 15.3\% & \textbf{100.0\%} & 15.3\% & 0.00 & 0.00 & \$0.102 \\
\bottomrule
\end{tabularx}
\end{table}

\begin{figure}[t]
\centering
\includegraphics[width=\linewidth]{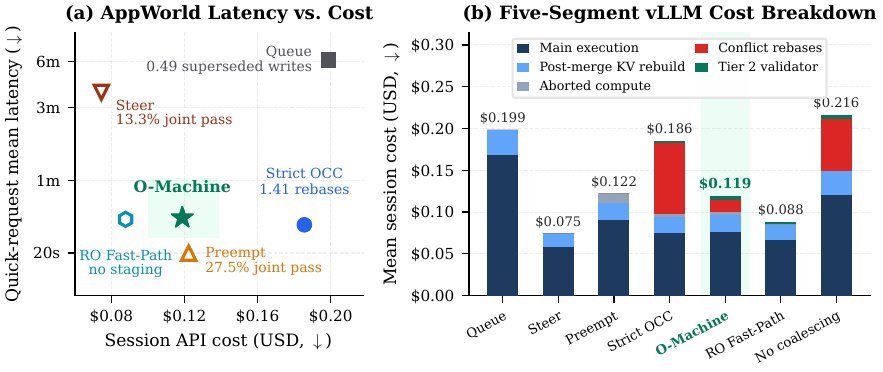}
\caption{AppWorld with InterventionBench at max effort across completed runs. (a) Mean quick-query latency versus mean session cost. (b) Cost breakdown including the ablation without arrival coalescing.}
\label{fig:bench_main}
\end{figure}

\textbf{Benchmark results.}\hspace{0.5em}On the 771 matched AppWorld tasks in Table~\ref{tab:bench_main}, \method{} cuts median quick-query latency 11.9-fold from 295.4s to 24.9s and session cost by 41\% relative to queueing.
Preemption answers fastest at 15.6s, but achieves 28.1\% joint pass compared with 41.5\% for \method{}. The read-only fast path costs \$0.086 and reaches 40.1\% joint pass on these single-writer tasks.
Buffered strict OCC achieves 42.5\% joint pass at 24.8s median latency, but even an unrelated query advances the history version and forces a rebase. Semantic validation cuts rebases from 1.42 to 0.14 per episode and cost from \$0.184 to \$0.117, a 37\% saving.

Figure~\ref{fig:bench_main}b breaks down costs across all completed runs in this setting. Rebase spending falls from \$0.0850 per session for strict OCC to \$0.0142 for \method{}, while Tier~2 spending rises from \$0.0026 to \$0.0041. Branch execution in \method{} achieves an 82.5\% prefix-cache hit rate, and rebuilding the cache after a merge costs \$0.021 per session.

On the Cancel subset in Table~\ref{tab:app_bench_splits}, queueing executes 3.44 superseded writes per episode and passes 36.5\% of tasks. \method{} passes all 105 Cancel tasks with no such writes.

On Gaia2, \method{} cuts median quick-query latency 18-fold from 436.5s to 24.2s and more than halves session cost from \$0.228 to \$0.102. Its 15.3\% joint pass rate ties the read-only fast path, ahead of strict OCC (11.1\%) and behind queueing (20.8\%).

\textbf{Multi-writer concurrency.}\hspace{0.5em}The read-only fast path queues a second writer. We test two or three concurrent writers per AppWorld environment (Table~\ref{tab:multi_writer}). MW Joint Pass requires all requests to succeed and their combined effects to satisfy the workload constraints.
On disjoint resources, \method{} and version-only OCC pass all 30 worlds with 0.00 and 1.90 rebases per episode, respectively.
On shared resources, \method{} matches the read-only fast path at 30/30. Median second-writer latency falls from 110.4s to 39.0s, while median episode duration rises from 121.2s to 159.1s (Table~\ref{tab:mw_times}).

\begin{table}[ht!]
\centering
\caption{Concurrent writers in AppWorld. We pool the 87 worlds completed by all eight strategies to compute overall MW Joint Pass, median second-writer latency, and mean API cost per episode.}
\label{tab:multi_writer}
\footnotesize
\setlength{\tabcolsep}{3.2pt}
\renewcommand{\arraystretch}{1.12}
\begin{tabularx}{\textwidth}{Xcccccc}
\toprule
\multirow{2}{*}{\textbf{Strategy}} & \multicolumn{4}{c}{\textbf{MW Joint Pass $\uparrow$}} & \multirow{2}{*}{\makecell{\textbf{Writer 2}\\\textbf{P50 $\downarrow$}}} & \multirow{2}{*}{\makecell{\textbf{Cost}\\\textbf{/ Ep. $\downarrow$}}} \\
\cmidrule(lr){2-5}
& \textbf{Disjoint (30)} & \textbf{Shared (30)} & \textbf{Cross-app (27)} & \textbf{Overall} & & \\
\midrule
Intra-session queueing & 100.0\% & 100.0\% & 0.0\% & 69.0\% & 92.0s & \$0.028 \\
Step-boundary steering & 100.0\% & 100.0\% & 33.3\% & 79.3\% & 77.1s & \$0.032 \\
Preemption & 3.3\% & 100.0\% & 29.6\% & 44.8\% & 38.2s & \$0.042 \\
Read-only fast-path & 100.0\% & 100.0\% & 0.0\% & 69.0\% & 87.1s & \$0.028 \\
Naive parallel & 100.0\% & 43.3\% & 0.0\% & 49.4\% & \textbf{35.9s} & \$0.031 \\
Version-only OCC & 100.0\% & 96.7\% & 63.0\% & 87.4\% & 47.0s & \$0.036 \\
Key-only OCC & 100.0\% & 93.3\% & 0.0\% & 66.7\% & \textbf{35.9s} & \textbf{\$0.027} \\
\omrow \textbf{\method{}} & 100.0\% & 100.0\% & \textbf{96.3\%} & \textbf{98.9\%} & 56.3s & \$0.038 \\
\bottomrule
\end{tabularx}
\end{table}

Cross-app tasks account for most of the gap between \method{} and version-only OCC. A new instruction can change or cancel a pending email without touching its resource keys.
Both OCC baselines here replace the arrival check of buffered strict OCC (Table~\ref{tab:specializations}) with unconditional branching. \method{} can coalesce the requests before sending the email. It passes 26 of 27 cross-app worlds, compared with 17 for version-only OCC and none for key-only OCC.

\begin{figure}[t]
\centering
\includegraphics[width=\linewidth]{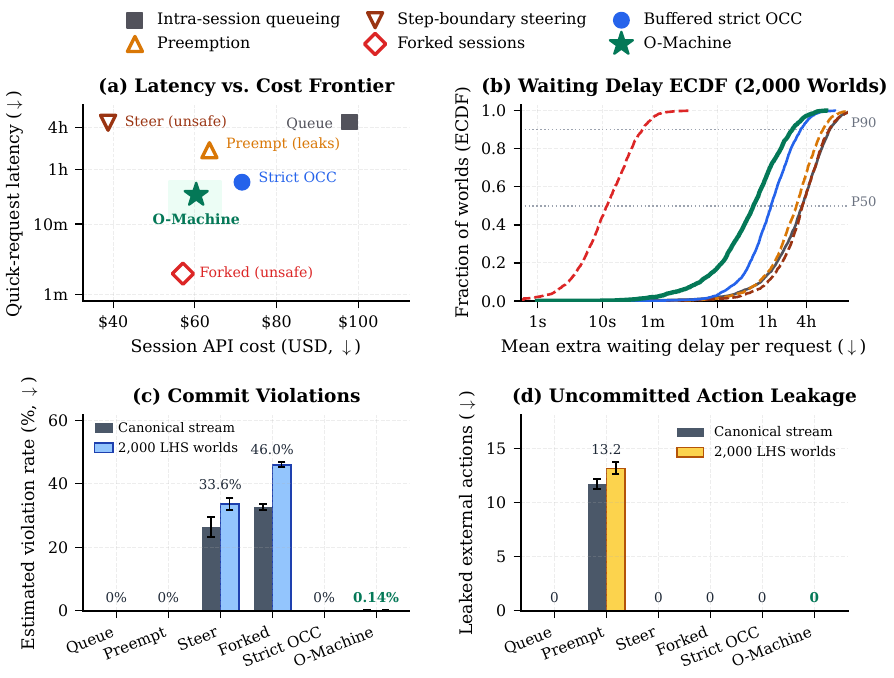}
\caption{Simulation results for 2,000 worlds. Panels (c) and (d) also show 500 canonical trials. Panel (c) reports the mean of the per-session violation estimates $\widehat{\varepsilon}_{\text{incons}}$.}
\label{fig:sim_main}
\end{figure}

\textbf{Simulation results.}\hspace{0.5em}Across the 2,000 worlds spanning 8K to 1M token histories in Figure~\ref{fig:sim_main}a, mean quick-request latency drops from 4.77h for queueing and 39.6m for buffered strict OCC to 26.1m for \method{}.
Mean session costs are \$97.93, \$71.55, and \$60.33, respectively. Tier~2 checks account for \$0.043 or 0.07\% of \method{}'s total spend. The median across worlds falls from 3.49h for queueing to 11.4m for \method{}. \method{} reduces extra wait relative to both baselines at every empirical quantile in Figure~\ref{fig:sim_main}b.

Preemption leaks 13.2 uncommitted actions per session. Step-boundary steering and forked sessions incur mean violation rates of 33.6\% and 46.0\%, respectively, compared with 0.14\% for \method{} (Figure~\ref{fig:sim_main}c).
\method{} releases no uncommitted actions (Figure~\ref{fig:sim_main}d). In 89 of the 2,000 worlds, an action following the original request still took effect after a full cancellation arrived. The lease had already closed the coalescing window, and each such action belonged to a committed batch.

In the separate set of 500 canonical trials, quick-request latency averages 39.6m for queueing, 6.4m for strict OCC, and 3.4m for \method{} at \$15.99 per session.

\begin{figure}[t]
\centering
\includegraphics[width=\linewidth]{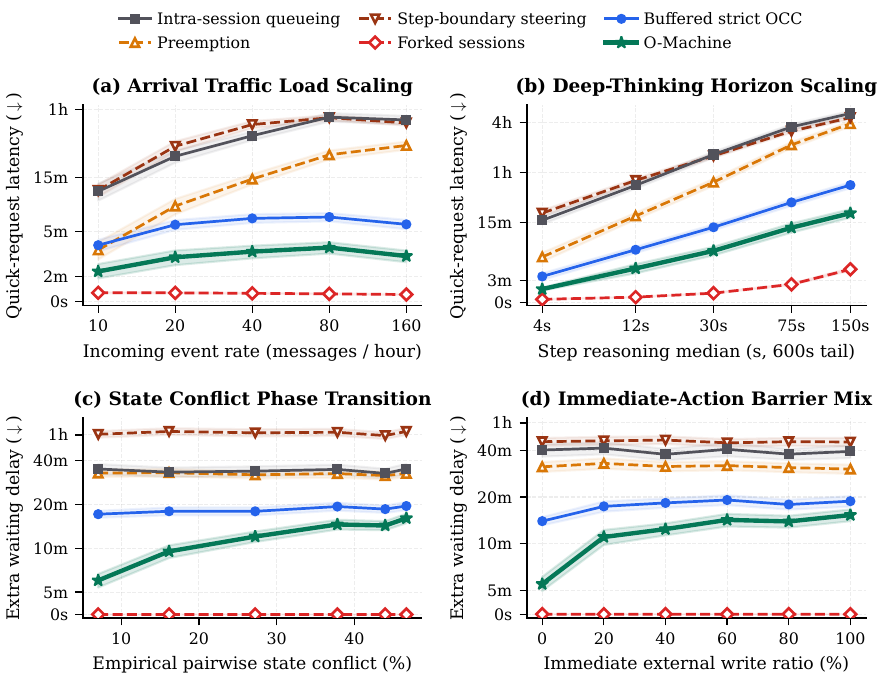}
\caption{Scaling sweeps across arrival traffic rate, step reasoning depth, pairwise state conflict, and immediate external write fraction over 250 trials per point.}
\label{fig:sim_scaling}
\end{figure}

\textbf{Scaling boundaries.}\hspace{0.5em}With \method{}, quick requests can run while a longer task is still reasoning. Across a 16-fold increase in traffic, mean quick-request latency stays between 2.2m and 3.6m (Figure~\ref{fig:sim_scaling}a).
Longer reasoning steps widen the gap with queueing. At a median of 150s per step, quick requests take 19.2m on average with \method{} and 5.1h under queueing (Figure~\ref{fig:sim_scaling}b).
On AppWorld, median quick-query latency with \method{} stays near 25s at both low and max effort (Appendix~\ref{app:bench_details}).

As conflicts become more frequent, the advantage over strict OCC narrows. At the highest conflict rate, mean extra wait is 16.1m with \method{} and 19.5m with strict OCC (Figure~\ref{fig:sim_scaling}c).
Even when every write is immediate, tasks can overlap before the first write, keeping mean extra wait below half that of queueing (Figure~\ref{fig:sim_scaling}d).

\subsection{Ablation Studies}
\label{sec:eval_ablation}

\begin{table}[ht!]
\centering
\caption{AppWorld mechanism ablations across 39 to 40 tasks per configuration at max reasoning effort. Write counts are per episode.}
\label{tab:bench_ablations}
\footnotesize
\setlength{\tabcolsep}{3.2pt}
\renewcommand{\arraystretch}{1.12}
\begin{tabularx}{\textwidth}{Xccccccc}
\toprule
\textbf{Configuration} & \makecell{\textbf{Quick}\\\textbf{P50 $\downarrow$}} & \makecell{\textbf{Joint}\\\textbf{Pass $\uparrow$}} & \makecell{\textbf{Uncommitted}\\\textbf{or Superseded}\\\textbf{Writes $\downarrow$}} & \makecell{\textbf{State}\\\textbf{Viol. $\downarrow$}} & \makecell{\textbf{Rebase}\\\textbf{/ Ep. $\downarrow$}} & \makecell{\textbf{Lease}\\\textbf{Wait $\downarrow$}} & \makecell{\textbf{Session}\\\textbf{Cost $\downarrow$}} \\
\midrule
\omrow \textbf{Full \method{}} & 32.6s & 42.5\% & 0.00 & 0.0\% & 0.10 & 0.0s & \$0.095 \\
No write staging & 25.6s & 45.0\% & 0.00 & 0.0\% & 0.10 & 0.0s & \$0.101 \\
No arrival coalescing & \textbf{24.9s} & 23.1\% & 0.20 & 7.7\% & 0.80 & 0.0s & \$0.216 \\
No Tier~1 filter & 25.3s & 40.0\% & 0.00 & 0.0\% & 0.10 & 0.0s & \$0.105 \\
Coupled $\theta = 0.05$ & 25.1s & 35.9\% & 0.00 & 0.0\% & 0.15 & 0.0s & \$0.101 \\
Full-history judge & \textbf{24.9s} & 43.6\% & 0.00 & 0.0\% & 0.10 & 0.0s & \$0.104 \\
High $\mathcal{A}_{\text{imm}}$, coarse lease & 25.1s & \textbf{46.2\%} & 0.00 & 0.0\% & \textbf{0.05} & 5.5s & \textbf{\$0.088} \\
High $\mathcal{A}_{\text{imm}}$, fine lease & 25.1s & 42.5\% & 0.00 & 0.0\% & 0.07 & 7.1s & \$0.099 \\
\bottomrule
\end{tabularx}
\end{table}

\textbf{Benchmark ablations.}\hspace{0.5em}Removing arrival coalescing has the largest effect on AppWorld (Table~\ref{tab:bench_ablations}). Joint pass falls from 42.5\% to 23.1\%, rebases rise eightfold, and session cost more than doubles. The final state contradicts the revised intent in 7.7\% of episodes.
Dropping Tier~1 filtering lowers joint pass to 40.0\% and raises cost to \$0.105, while disabling write staging produces no uncommitted or superseded writes on these 40 tasks, each with one primary writer.
Under high immediate-action load, coarse and fine leases incur 5.5s and 7.1s mean lease wait while quick-query P50 stays at 25.1s because short queries execute between write barriers.
On InterventionBench, we record 2,912 commit flushes, a 2.05\% partial failure rate, and a 0.1\% buffer pruning error rate for free-text revisions.

\begin{table}[ht!]
\centering
\caption{Simulation component ablation over 500 trials under elevated contention and revision load.}
\label{tab:ablations}
\small
\setlength{\tabcolsep}{4.5pt}
\renewcommand{\arraystretch}{1.12}
\begin{tabularx}{\textwidth}{Xcccccc}
\toprule
\textbf{Configuration} & \makecell{\textbf{Extra}\\\textbf{Wait $\downarrow$}} & \makecell{\textbf{Quick}\\\textbf{Lat. $\downarrow$}} & \makecell{\textbf{Session}\\\textbf{Cost $\downarrow$}} & \makecell{\textbf{Wasted}\\\textbf{Cost $\downarrow$}} & \makecell{\textbf{Est. Viol.}\\\textbf{Rate $\downarrow$}} & \makecell{\textbf{Leaked}\\\textbf{Actions $\downarrow$}} \\
\midrule
\omrow \textbf{Full \method{}} & 10.1m & 6.7m & \textbf{\$16.22} & \textbf{\$5.74} & 0.16\% & 0.00 \\
No write staging & \textbf{6.4m} & \textbf{2.3m} & \$16.87 & \$6.30 & 3.53\% & 40.24 \\
No arrival coalescing & 14.6m & 6.4m & \$28.67 & \$17.64 & 0.14\% & 0.00 \\
No Tier~1 filter & 10.0m & 6.5m & \$16.29 & \$5.76 & 0.52\% & 0.00 \\
No early barrier & 11.8m & 7.5m & \$16.53 & \$5.99 & \textbf{0.10\%} & 0.00 \\
\bottomrule
\end{tabularx}
\end{table}

\textbf{Simulation ablations.}\hspace{0.5em}Under multi-writer contention in Table~\ref{tab:ablations}, disabling write staging cuts extra wait to 6.4m but leaks 40.24 uncommitted actions per session and raises violations from 0.16\% to 3.53\%.
Disabling arrival coalescing triples wasted spend from \$5.74 to \$17.64, lifts total cost by 77\% to \$28.67, and adds 44\% to extra wait.
Dropping Tier~1 filtering routes explicit key overlaps through Tier~2, raising violations from 0.16\% to 0.52\% and validator spend by 33\%, while removing early immediate-barrier validation discards valid speculative prefixes whenever $v_u < v$, increasing rebases by 33\% and extra wait by 17\%.

\begin{figure}[t]
\centering
\includegraphics[width=\linewidth]{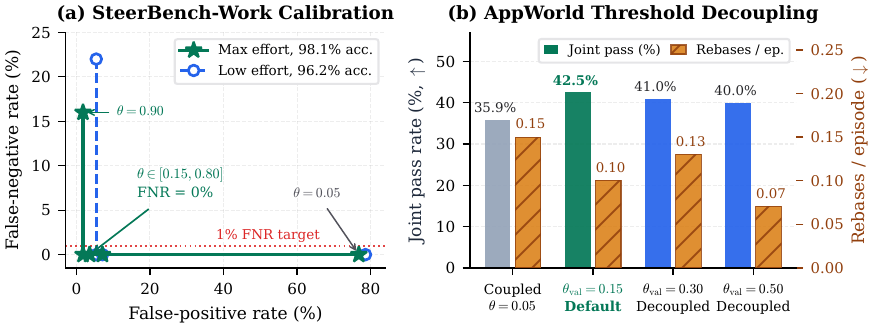}
\caption{SteerBench-Work calibration across 106 tasks and the AppWorld threshold ablation. Legend accuracies in (a) use $\theta=0.15$.}
\label{fig:bench_judge}
\end{figure}

\begin{figure}[!t]
\centering
\includegraphics[width=\linewidth]{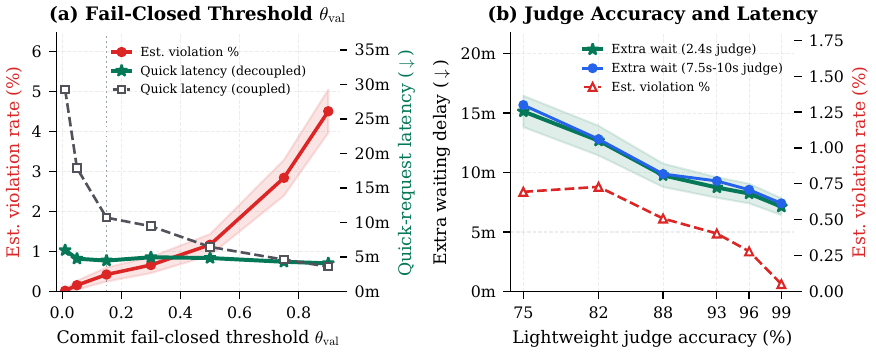}
\caption{Simulated sensitivity to the commit threshold with separate or coupled arrival thresholds and to judge accuracy and latency at 65\% implicit dependency probability.}
\label{fig:sim_robustness}
\end{figure}

\textbf{Judge sensitivity.}\hspace{0.5em}On SteerBench-Work, Tier~2 misses no conflicts at the tested thresholds from 0.15 to 0.80 (Figure~\ref{fig:bench_judge}a). At $\theta=0.15$, accuracy reaches 98.1\% at max effort and 96.2\% at low effort, with false-positive rates of 3.6\% and 7.1\%, respectively. At $\theta=0.90$, false-negative rates rise to 16.0\% and 22.0\%.
Median judge latency is 16.1s at max effort and 16.6s at low effort. Appendix~\ref{app:judge_limits} examines longer delays.
Coupling arrival and commit thresholds at $\theta = 0.05$ on AppWorld in Figure~\ref{fig:bench_judge}b lowers joint pass from 42.5\% to 35.9\% and raises rebases from 0.10 to 0.15, while decoupled thresholds $\theta_{\text{val}} \in \{0.15, 0.30, 0.50\}$ hold joint pass between 40.0\% and 42.5\% with zero violations.
Feeding full histories to the judge raises validator spend by 72\% from \$0.0038 to \$0.0065 per episode.
In simulation (Figure~\ref{fig:sim_robustness}a), tightening $\theta_{\text{val}}$ from 0.90 to 0.01 cuts violations from 4.50\% to 0.02\% while keeping quick latency between 4.1m and 6.0m at $\theta_{\text{arr}} = 0.80$, compared with 29.3m when both thresholds are 0.01.
Across 75\% to 99\% judge accuracy in Figure~\ref{fig:sim_robustness}b, violations remain below 0.75\% and the slower judge adds at most 0.6m of extra wait.
\FloatBarrier

\section{Discussion}
\label{sec:discussion}

\begingroup
\setlength{\parskip}{4pt plus 2pt minus 1pt}
\linespread{0.93}\selectfont
\textbf{Operating trade-offs.}\hspace{0.5em}We view \method{} as a practical compromise among responsiveness, task quality, consistency, and computational cost.
Preemption answers short queries faster, a read-only fast path is particularly economical on single-writer workloads, and buffered strict OCC achieves a slightly higher joint pass rate on AppWorld with InterventionBench.
The cross-app tasks expose a limit of queueing. An instruction can arrive in time to change a pending action yet sit in the queue until that action is irreversible.
A persistent agent encounters all of these workloads over the course of its operation, often within the same conversation.
A simple question may be followed by a revision to an ongoing task or a request that changes shared state.
Our goal is to accommodate this diversity within a single execution framework, leaving the agent responsible for deciding how concurrent work should proceed.

\textbf{A transitional architecture.}\hspace{0.5em}We believe that AGI must be capable of managing its own attention.
Today, users routinely decide which conversation to open, which tasks to run in parallel, and where to communicate a change of plan.
In doing so, they perform part of the coordination that we would expect a generally intelligent system to handle on its own.
As AI becomes capable of undertaking an increasing share of human work, this arrangement becomes increasingly difficult to sustain.

We expect human interaction with AGI to converge toward a single, unified point of contact.
The form of this interaction may vary considerably, from text and speech to images, video, and physical actions.
A person should be able to express an intention as naturally as it arises, leaving the system to determine what deserves attention, how ongoing activities relate to one another, and when to act.

We regard \method{} as a transitional architecture on the path toward this vision.
Its design reflects the inference speed of current language models, the turn-based interactions on which they are trained, and the discrete interfaces through which they access external tools.
Future systems may operate through continuous streams of perception and real-time decoding, potentially supporting full-duplex multimodal interaction.
How such systems will organize their internal computation remains an open question.
We believe that AGI should be able to take on more work without demanding more of our attention.

\textbf{From personal intelligence to the Agentic Web.}\hspace{0.5em}As AI systems become more capable and persistent, we expect people to delegate an increasing share of their daily lives and work to personal agents.
Over months and years of interaction, these agents can develop a deep understanding of their users' preferences, relationships, habits, and long-term goals.
The extent to which an agent can act independently will increasingly depend on how well it understands the person it represents.
We envision personal digital twins emerging from this process, capable of making many of the everyday judgments that would otherwise require their users' direct involvement.

Much of human activity involves coordinating with others.
As more individuals and organizations delegate these responsibilities to their agents, a growing fraction of the communication that currently takes place between people will move to direct exchanges between agents.
Scheduling, negotiation, information exchange, and the coordination of shared work can all take place continuously in the background.
We expect these interactions to give rise to an Agentic Web operating alongside the human-facing Internet.
In such a world, the amount of communication among intelligent systems could grow considerably even as the demands on human attention decline.

\looseness=-1
An attacker who compromises a personal agent could access private data and act in the user's name across many services.
Even a routine tool call could inadvertently expose credentials for another service, allowing a breach in one system to spread to another.
The more coordination we delegate to our agents, the less of it we will see. We will need control over what our agents disclose and what they agree to on our behalf, without having to supervise every exchange.\par
\endgroup

\section{Related Work}
\label{sec:related}

\textbf{Persistent agent harnesses.}\hspace{0.5em}Building on the sequential ReAct loop~\citep{yao2023react}, modern harnesses such as OpenHands~\citep{wang2025openhands} execute multi-step tool workflows over one conversation history. Recent work studies cross-task continuity in No Reset~\citep{froger2026noreset}, mid-task revisions in InterruptBench~\citep{zou2026interruptbench}, hierarchical execution-state memory in MAGE~\citep{chen2026mage}, and checkpointed recovery in AgentRewind~\citep{zhuang2026agentrewind}.
AIOS~\citep{mei2025aios} improves throughput by scheduling requests across agents and saving and restoring their execution contexts.
In \method{}, overlapping tasks share one history, so a later message can revise a task that is still running.

\textbf{Asynchronous agent execution.}\hspace{0.5em}
Speculative Actions~\citep{ye2026speculative} uses faster models to predict candidate actions and runs them in parallel within a single task, whereas Revisable by Design~\citep{zhai2026revisable} formalizes action reversibility and earliest-conflict rollback to absorb mid-stream user edits along an active trajectory.
At the inference layer, AsyncLLM~\citep{yakushev2026asyncllm} runs concurrent coroutines over shared key-value cache blocks in a custom engine, and RETIRE~\citep{zhang2026retire} introduces versioned serving control planes to reclaim obsolete work and inherit validated cache states on interrupts.
\method{} coordinates separate user requests and background triggers at the harness level using unmodified serving APIs.

\textbf{Concurrency control.}\hspace{0.5em}Serializability~\citep{papadimitriou1979serializability} characterizes when a concurrent schedule is equivalent to a serial one. Optimistic concurrency control~\citep{kung1981optimistic} validates read and write sets, while Sagas~\citep{garciamolina1987sagas} use compensating transactions to recover from partial execution. Commutativity can expose safe parallelism in databases and multicore systems~\citep{weihl1988commutativity,clements2013commutativity}.
Extending these principles to tool-using agents, ATCC~\citep{zhou2026atcc} dynamically switches between optimistic and pessimistic concurrency control for autonomous SQL workloads over relational records, while Cordon~\citep{chen2026cordon} wraps individual agent tasks in shadow-state execution and an effect outbox to validate cross-step policies before external release.
For \method{}, the key validation question is whether intervening commits would change the external effects of a concurrent trajectory.

\section{Conclusion}
\label{sec:conclusion}

We presented \method{}, an asynchronous agent harness for concurrent execution over a shared history.
Our theoretical analysis and empirical results demonstrate that a single agent can remain responsive to new requests, adapt to evolving user intent, and preserve useful work across concurrent tasks.
When a new request arrives, a persistent agent must decide which tasks need to change and which can continue as planned.

\bibliography{references}
\bibliographystyle{rlc}

\newpage
\appendix
\section{Proofs for Section~\ref{sec:analysis}}
\label{app:proofs}

\begin{proof}[Proof of Proposition~\ref{prop:safety_liveness}]
\textbf{Release invariant.}\hspace{0.5em}After each atomic transition,
\begin{equation}
\mathcal{W} = \left(\bigcup_{m=1}^{v}\operatorname{ids}(\sigma_m)\right) \cup W_L,
\end{equation}
where $W_L$ contains the IDs released by the current lease holder. It is empty when $L=\bot$ and satisfies $W_L\subseteq\operatorname{ids}(B_L)$ otherwise. The invariant holds initially. \textsc{OnArrive} changes only unlocked branches, whose pending effects are private. Ordinary steps extend $B_u$ without changing $\mathcal W$.

At the first immediate barrier, a failed check rebases the new holder before any release. At a successful barrier, $B_u$ already contains the proposed actions. Releasing it adds $\operatorname{ids}(B_u)$ to $\mathcal W$. The holder retains these actions through subsequent barriers. \textsc{TryCommit} can reject only an unlocked branch, which discards its buffer before any lease grant. A successful commit records $\sigma_{v+1}=B_u$ and releases the remaining effects. If $L=u$, this commit absorbs $W_L$ and frees the lease. Thus all transitions preserve the invariant.

\textbf{Liveness.}\hspace{0.5em}Each input joins one batch. Merges preserve every input, and rebases retain the batch. Once all arrivals have been processed, at most $N$ branches remain and none can be preempted.

After at most one rebase on entry, a lease holder runs without intervening commits. By hypothesis it terminates, passes the $L=u$ guard, and releases the lease in finite time. An unlocked branch can commit directly, reach a barrier, or fail validation. Each failure increments $r_u$, forcing a lease at the cap. With finitely many possible retries, fair scheduling and termination of uninterrupted attempts guarantee a commit in finite time whenever any branch remains. Induction gives $t_i^{\text{eff}}<\infty$ for all $i$. At termination $L=\bot$ and $v=M$, so the invariant yields $\mathcal A_{\text{leak}}(R)=\varnothing$.
\end{proof}

\begin{proof}[Proof of Proposition~\ref{prop:consistency}]
Let $I_m$ denote the violation indicator in~\eqref{eq:metrics_row1} for the commit of $u$ at version $m$.
If $\Delta_{v_u:m-1}\perp u$, including an empty suffix when $v_u=m-1$, the buffer hypothesis and Definition~\ref{def:commutativity} give
\[
\sigma_m=B_u\ \approx\ \sigma(\mathcal O^*(\mathcal H_{v_u}\mathbin{\Vert}X_m))
\ \approx\ \sigma(\mathcal O^*(\mathcal H_{m-1}\mathbin{\Vert}X_m)),
\]
so $I_m=0$. Otherwise, committing from $v_u<m-1$ requires a false acceptance at commit or at an earlier barrier. In the latter case the lease keeps the validated suffix unchanged until commit.

On each attempt a barrier check retains the lease and a passing commit check commits atomically. A failed commit check increments $r_u$ and grants a lease at the cap. Hence each trajectory makes at most $r_{\max}$ checks. In-place coalescing retains the counter, and each arrival creates at most one new trajectory, even on a merge. Thus $Q_{\text{val}}\le r_{\max}N$.

Let $J_q$ indicate a false acceptance at call $q$, with $J_q=0$ beyond $Q_{\text{val}}$. Each violation needs a distinct false acceptance, which need not itself cause a violation. Consequently
\[
M\varepsilon_{\text{incons}}(R)=\sum_{m=1}^M I_m\ \le\ \sum_{q=1}^{Q_{\text{val}}} J_q .
\]
The history $\mathcal F_{q-1}$ just before decision $q$ (or at termination if absent) determines whether the call occurs. Given this history, $J_q$ has mean at most $p_{\text{fn}}$ on a noncommuting pair and zero otherwise. Therefore
\begin{equation}
\begin{aligned}
\mathbb{E}\bigl[M\,\varepsilon_{\text{incons}}(R)\bigr]
&\le \sum_{q=1}^{r_{\max}N}\mathbb E\!\left[\mathbb I[Q_{\text{val}}\ge q]\,\mathbb E[J_q\mid\mathcal F_{q-1}]\right]
\\[-1pt] &\le p_{\text{fn}} \sum_{q=1}^{r_{\max} N} \Pr[Q_{\text{val}} \ge q]
= p_{\text{fn}}\,\mathbb{E}[Q_{\text{val}}]
\le r_{\max}\,p_{\text{fn}}\,N.
\end{aligned}
\end{equation}
Without coalescing, $M = N$ deterministically, so dividing by $N$ gives $\mathbb{E}[\varepsilon_{\text{incons}}(R)] \le r_{\max}\,p_{\text{fn}}$.
If $p_{\text{fn}}=0$, every $J_q$ vanishes almost surely. The count inequality and $M\ge1$ give $\varepsilon_{\text{incons}}(R)=0$ almost surely for any false-conflict rate.
\end{proof}

\begin{proof}[Proof of Proposition~\ref{prop:efficiency}]
\textbf{Intra-session queueing.}\hspace{0.5em}FIFO execution gives $t_1^{\text{eff}}=\tau_1$ and $t_{k+1}^{\text{eff}}=\tau_1+k\tau_s$ since all brief inputs arrive before $\tau_1$. Substituting into~\eqref{eq:metrics_row1} gives
\begin{align}
\rho(R_{\text{queue}})
&= \frac{1}{K+1}\!\left(\frac{\tau_1}{\tau_1} + \sum_{k=1}^{K}\frac{\tau_1 + k\tau_s - kh}{\tau_s}\right) \\
&= \frac{1}{K+1}\!\left(1 + \frac{K\tau_1 - \frac{K(K+1)}{2}h}{\tau_s} + \frac{K(K+1)}{2}\right)
\;\ge\; \frac{K}{K+1}\,\frac{\tau_1 - \frac{K+1}{2}h}{\tau_s}.
\end{align}
At $h = \frac{\tau_1}{K+1}$, both timing conditions hold whenever $\tau_s + \tau_{\text{chk}} < h$, giving $\rho(R_{\text{queue}}) \ge \frac{K}{2(K+1)}\frac{\tau_1}{\tau_s} \ge \frac{1}{4}\frac{\tau_1}{\tau_s} = \Omega(\tau_1 / \tau_s)$.

\textbf{Brief tasks.}\hspace{0.5em}In either concurrent strategy, $x_2$ sees only $u_1$. Its check and execution finish before the next brief arrival because $\tau_{\text{chk}}+\tau_s<h$. By induction, each $x_{k+1}$ checks once against $u_1$ and commits at $kh+\tau_{\text{chk}}+\tau_s<\tau_1$ with no version change during execution. The brief tasks cost $K(C_s+c_{\text{chk}})$.

\textbf{Buffered strict OCC.}\hspace{0.5em}At $\tau_1$ the version has advanced from $0$ to $K$. The long task restarts once and finishes without further intervening commits. Thus $t_1^{\text{eff}}=2\tau_1$ and
\[
\eta(R_{\text{occ}})=\frac{2C_1+K(C_s+c_{\text{chk}})}{C_1+KC_s}
=1+\frac{C_1+Kc_{\text{chk}}}{C_1+KC_s}.
\]

\textbf{Algorithm~\ref{alg:staged_commute}.}\hspace{0.5em}The long task validates once at $\tau_1$. Since $\Delta_{0:K}\perp u_1$, its rejection indicator $Z$ satisfies $\mathbb E[Z]\le p_{\text{fp}}$. Rejection adds one attempt without further checks, so $t_1^{\text{eff}}=(1+Z)\tau_1+\tau_{\text{chk}}$. Thus
\begin{equation}
\rho(R_{\text{alg}})
= \frac{1}{K+1}\!\left[\left(1 + Z + \frac{\tau_{\text{chk}}}{\tau_1}\right) + K\!\left(1 + \frac{\tau_{\text{chk}}}{\tau_s}\right)\right]
\;\le\; 1 + \frac{\tau_{\text{chk}}}{\tau_s} + \frac{Z}{K + 1},
\end{equation}
using $\tau_s < \tau_1$.
Similarly, $C_{\text{total}}(R_{\text{alg}}) = (1 + Z)C_1 + K C_s + (K + 1)c_{\text{chk}}$, so
\begin{equation}
\eta(R_{\text{alg}}) = 1 + \frac{Z C_1 + (K + 1)\,c_{\text{chk}}}{C_1 + K C_s}.
\end{equation}
Taking expectations with $\mathbb{E}[Z] \le p_{\text{fp}}$ yields~\eqref{eq:sce_bounds}.
\end{proof}

\section{Simulation Environment and Parameter Ranges}
\label{app:sim_params}

Table~\ref{tab:sim_params} lists 17 sampled dimensions and three separately balanced reasoning families. Existing resources receive weights based on discounted usage counts and exponential recency. The Pitman--Yor concentration $\theta_{\text{crp}}$ controls innovation. For $n_i>0$, the target working-set size is $\min\{10,1+\operatorname{Poisson}(0.45\ln(1+n_i))\}$. A Gaussian copula with correlation $\alpha$ couples complexity to reasoning time.
Revisions draw $\beta=1$ with probability $0.30$, otherwise $\operatorname{Beta}(2,3)$ floored at $0.05$. Values $\beta\ge0.999$ count as full cancellations. Uncached and cached prefill run at 15K and 150K tokens per second. Uncached input costs \$2.50 per million tokens, with $\gamma=0.10$ and $\omega=4$ in~\eqref{eq:oracle_cost}. In the 9 of 2,000 worlds with no quick requests as defined in Section~\ref{sec:eval_setup}, we use the arrivals with the fewest tool calls. We weight sessions equally.

\begin{table}[ht!]
\centering
\caption{Canonical workload defaults and 2,000-world Latin-hypercube parameter bounds.}
\label{tab:sim_params}
\small
\setlength{\tabcolsep}{0pt}
\begin{tabular*}{\textwidth}{@{\extracolsep{\fill}}lll@{}}
\toprule
\textbf{Parameter} & \textbf{Canonical Setting} & \textbf{Ensemble Range} \\
\midrule
Arrivals per session $N$ & $28$ & $[18,\; 48]$ \\
Weibull inter-arrival mean & $75\text{s},\; k = 0.72$ & $[15\text{s},\; 360\text{s}],\; k = 0.72$ \\
Tool calls $n_i$ median and cap & $2.0,\; \text{max } 24$ & $[1.0,\; 6.5],\; \text{max } 25$ \\
Step reasoning median and cap & $12\text{s},\; \text{max } 600\text{s}$ & $[4\text{s},\; 75\text{s}],\; \text{max } 600\text{s}$ \\
Reasoning distribution family & Log-normal & Log-normal, bimodal, trunc.\ normal \\
Complexity correlation $\alpha$ & $0.35$ & $[0.00,\; 0.65]$ \\
Tool execution median and cap & $6\text{s},\; \text{max } 3000\text{s}$ & $[1.5\text{s},\; 60\text{s}],\; \text{max } 3000\text{s}$ \\
Initial history $\ell(\mathcal{H}_0)$ & Median $128\text{K}$ tokens & $[8\text{K},\; 1\text{M}]$ tokens \\
Decode throughput & $60\text{ tok/s}$ & $[40,\; 95]\text{ tok/s}$ \\
Pitman--Yor innovation $\theta_{\text{crp}}$ & $4.5$ & $[0.30,\; 24.0]$ log-scaled \\
Pitman--Yor discount & $0.35$ & $[0.00,\; 0.70]$ \\
Recency weight and half-life & $2.5,\; 180\text{s}$ & $[0.50,\; 5.0],\; 180\text{s}$ \\
Implicit dependency share & $0.35$ & $[0.15,\; 0.70]$ \\
Revision hazard rate $\lambda_{\text{rev}}$ & $0.085$ & $[0.00,\; 0.16]$ \\
External write probability & $0.55$ & $[0.20,\; 0.85]$ \\
Immediate write share $p_{\text{imm}}$ & $0.18$ & $[0.00,\; 0.50]$ \\
Tier~2 latency median and cap & $2.4\text{s},\; \text{max } 10\text{s}$ & $[1.2\text{s},\; 8.0\text{s}],\; \text{max } 10\text{s}$ \\
Tier~2 boundary accuracy $p_{\text{acc}}$ & $96\%$ & $[92.0\%,\; 98.5\%]$ \\
\bottomrule
\end{tabular*}
\end{table}

\textbf{Dependency labels.}\hspace{0.5em}On arrival, $Y=1$ if the revision targets the active batch. At validation, $Y=1$ if a suffix write intersects a trajectory read or write, including implicit keys. Otherwise $Y=0$. At an early barrier the simulator uses the full sampled plan, including remaining steps, to assign $Y$. Only the simulation uses these labels. The runtime judge receives the footprints in Section~\ref{sec:commutativity_predicates}.

\FloatBarrier
\textbf{Tier~2 score.}\hspace{0.5em}Let $b=0.70$ and let $s$ be the maximum cosine across pairs of intent vectors from the two footprints. Set $s=b$ if either set is empty. For target boundary accuracy $p_{\text{acc}}$ and standard normal CDF $\Phi$, set $d'=2\Phi^{-1}(p_{\text{acc}})$. Each unresolved pair receives the score
\[
\mu=\begin{cases}1 & Y=1,\\ s-b & Y=0,\end{cases}
\qquad Z_{\text{judge}}\sim\mathcal N(d'\mu,1),
\qquad
p_{\text{dep}}=\frac{1}{1+\exp\!\left(-d'Z_{\text{judge}}+(d')^2/2\right)} .
\]
The judge applies the arrival and validation thresholds in Section~\ref{sec:commutativity_predicates} to $p_{\text{dep}}$. At threshold $0.5$, the positive class and negatives with $s=b$ each have correct decision probability $p_{\text{acc}}$. For a positive pair sent to Tier~2, the conditional probability of a miss follows by inverting the score,
\[
\Pr[p_{\text{dep}}\le\theta\mid Y=1,\ \text{Tier~2}]
=\Phi\!\left(\frac{1}{d'}\log\frac{\theta}{1-\theta}-\frac{d'}{2}\right).
\]
This probability concerns the synthetic label $Y$. Proposition~\ref{prop:consistency} conditions on semantic noncommutativity and applies to the complete validator, including Tier~1.

\textbf{Judge cost.}\hspace{0.5em}A compact footprint counts the input tokens plus 6\% of each retained step's observation and output tokens, rounded and clipped to 12--256 tokens per step. Each Tier~2 call bills 160 fixed input tokens, at least 32 content tokens, and 48 output tokens. The default rates are \$0.15 per million input tokens and \$0.60 per million output tokens.

\textbf{Verification.}\hspace{0.5em}Let $V_m$ indicate a mismatch between a retained read or write version and its value just before commit $m$, and $U_m$ indicate that the batch retained a superseded action. The session statistic is $\widehat{\varepsilon}_{\text{incons}}=M^{-1}\sum_{m=1}^M\mathbb I[V_m\lor U_m]$. We average these session rates across worlds, so each world carries equal weight regardless of how many inputs coalesce.
Leakage compares released and committed action IDs. For the separate cancellation check, we record the first release of each action tagged as generated under the original intent. We count a world once if any such release follows the arrival of a full cancellation targeting that task.

\clearpage
\section{Extreme Judge Latency and Cost Boundaries}
\label{app:judge_limits}

\begin{figure}[ht!]
\centering
\includegraphics[width=\linewidth]{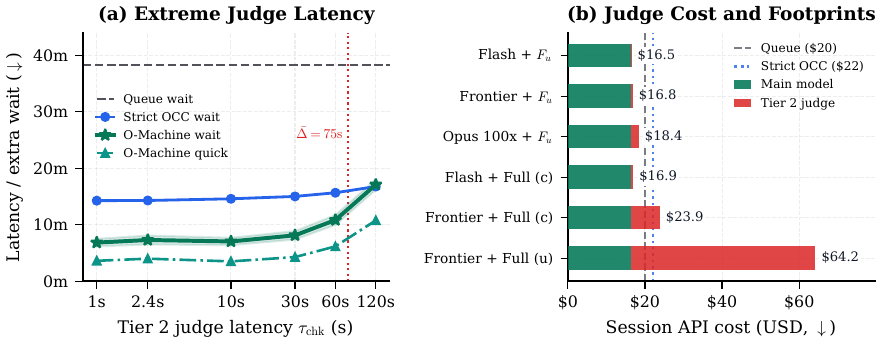}
\caption{Extreme Tier~2 latency sweep from 1s to 120s and session API costs for compact and full-history inputs. The dashed vertical line in (a) marks the mean arrival interval $\bar{\Delta}=75\text{s}$ in the canonical workload.}
\label{fig:appendix_judge_limits}
\end{figure}

We vary judge latency and billing separately on the canonical workload, using 250 trials per setting. Figure~\ref{fig:appendix_judge_limits} and Table~\ref{tab:judge_cost_ablation} report the resulting delays and costs.

\textbf{Delay at the commit gate.}\hspace{0.5em}At 60s per Tier~2 call, mean extra wait is 10.8m for \method{} and 15.7m for strict OCC, with quick latencies of 6.2m and 7.5m (Figure~\ref{fig:appendix_judge_limits}a). At 120s, the sample means for extra wait reverse order, reaching 17.1m and 16.8m, respectively.
Only some arrivals lead to a serialized Tier~2 check. At 120s we observe 15.5 such checks on average per 28 arrivals, including immediate barriers.

\begin{table}[ht!]
\centering
\caption{Mean session spend over 250 canonical trials. Queueing costs \$20.00 and strict OCC costs \$22.11.}
\label{tab:judge_cost_ablation}
\small
\setlength{\tabcolsep}{0pt}
\begin{tabular*}{\textwidth}{@{\extracolsep{\fill}}lcccc@{}}
\toprule
\textbf{Judge Configuration} & \makecell{\textbf{Rate per 1M}\\\textbf{Input / Output}} & \makecell{\textbf{Judge}\\\textbf{Cost}} & \makecell{\textbf{Total}\\\textbf{Cost}} & \makecell{\textbf{Judge}\\\textbf{Share}} \\
\midrule
Flash with compact $F_u$ & \$0.15 / \$0.60 & \$0.02 & \$16.52 & 0.1\% \\
Frontier with compact $F_u$ & \$2.50 / \$10.00 & \$0.30 & \$16.81 & 1.8\% \\
Opus-class with compact $F_u$ & \$15.00 / \$75.00 & \$1.89 & \$18.39 & 10.3\% \\
\midrule
Flash with full history, cached & \$0.15 / \$0.60 & \$0.44 & \$16.95 & 2.6\% \\
Flash with full history, uncached & \$0.15 / \$0.60 & \$2.86 & \$19.37 & 14.8\% \\
Frontier with full history, cached & \$2.50 / \$10.00 & \$7.34 & \$23.85 & 30.8\% \\
Frontier with full history, uncached & \$2.50 / \$10.00 & \$47.68 & \$64.19 & 74.3\% \\
\bottomrule
\end{tabular*}
\end{table}

\textbf{Footprint costs.}\hspace{0.5em}Holding judge decisions fixed isolates the effect of billing for compact footprints versus full histories (Table~\ref{tab:judge_cost_ablation}). At frontier prices, judge spend rises from \$0.30 for compact inputs to \$7.34 for cached full histories and \$47.68 for uncached full histories. The corresponding session totals are \$16.81, \$23.85, and \$64.19.
The Opus-class setting in Figure~\ref{fig:appendix_judge_limits}b charges $100\times$ the Flash input price and $125\times$ its output price. With compact footprints, total session cost is \$18.39, below queueing at \$20.00 and strict OCC at \$22.11.

\clearpage
\section{Additional Benchmark Results}
\label{app:bench_details}

Tables~\ref{tab:app_bench_full} through~\ref{tab:app_vllm_cost} report full completed benchmark runs, intervention and split breakdowns, the SteerBench-Work threshold sweep, and five-segment vLLM cost accounting.
On the 29 matched AppWorld low-effort tasks where every strategy finishes without timeout, median quick latency is 219.7s for queueing, 158.1s for steering, 14.8s for preemption, 25.2s for read-only fast-path, 25.3s for strict OCC, and 26.1s for \method{}, with joint pass at 20.7\%, 10.3\%, 24.1\%, 37.9\%, 41.4\%, and 41.4\%, respectively.

\begin{table}[ht!]
\centering
\caption{Full completed benchmark runs across AppWorld at max and low reasoning effort and Gaia2 at max effort. Write counts are per episode.}
\label{tab:app_bench_full}
\scriptsize
\setlength{\tabcolsep}{2.8pt}
\renewcommand{\arraystretch}{1.1}
\begin{tabularx}{\textwidth}{Xcccccccccc}
\toprule
\textbf{Strategy} & \textbf{$N$} & \makecell{\textbf{Quick}\\\textbf{P50}} & \makecell{\textbf{Quick}\\\textbf{Mean}} & \makecell{\textbf{Task}\\\textbf{Pass}} & \makecell{\textbf{Quick}\\\textbf{Acc.}} & \makecell{\textbf{Joint}\\\textbf{Pass}} & \makecell{\textbf{Uncommitted}\\\textbf{or Superseded}\\\textbf{Writes}} & \makecell{\textbf{State}\\\textbf{Viol.}} & \makecell{\textbf{Rebase}\\\textbf{/ Ep.}} & \makecell{\textbf{Session}\\\textbf{Cost}} \\
\midrule
\multicolumn{11}{l}{\textit{AppWorld with InterventionBench, max effort}} \\
Queueing & 779 & 296.7s & 368.5s & 27.2\% & 94.9\% & 25.6\% & 0.49 & 8.6\% & 0.00 & \$0.199 \\
Steering & 799 & 190.3s & 226.7s & 35.9\% & 58.0\% & 13.3\% & 0.00 & 0.0\% & 0.00 & \$0.075 \\
Preemption & 796 & 15.6s & 20.0s & 40.2\% & 93.7\% & 27.5\% & 0.00 & 0.0\% & 0.00 & \$0.122 \\
RO fast-path & 798 & 25.0s & 33.3s & 39.1\% & 99.9\% & 39.1\% & 0.00 & 0.0\% & 0.00 & \$0.088 \\
Strict OCC & 786 & 24.8s & 30.6s & 42.1\% & 99.9\% & 42.0\% & 0.01 & 0.2\% & 1.41 & \$0.186 \\
\omrow \textbf{\method{}} & 795 & 25.1s & 34.1s & 41.1\% & 99.8\% & 40.8\% & 0.00 & 0.0\% & 0.14 & \$0.119 \\
\midrule
\multicolumn{11}{l}{\textit{AppWorld with InterventionBench, low effort}} \\
Queueing & 30 & 231.9s & 316.5s & 20.0\% & 100.0\% & 20.0\% & 0.17 & 6.7\% & 0.00 & \$0.123 \\
Steering & 30 & 158.1s & 191.1s & 33.3\% & 65.0\% & 10.0\% & 0.00 & 0.0\% & 0.00 & \$0.053 \\
Preemption & 30 & 14.9s & 14.9s & 36.7\% & 93.3\% & 23.3\% & 0.00 & 0.0\% & 0.00 & \$0.083 \\
RO fast-path & 30 & 25.0s & 26.3s & 36.7\% & 100.0\% & 36.7\% & 0.00 & 0.0\% & 0.00 & \$0.057 \\
Strict OCC & 29 & 25.3s & 26.9s & 41.4\% & 100.0\% & 41.4\% & 0.00 & 0.0\% & 1.24 & \$0.100 \\
\omrow \textbf{\method{}} & 30 & 26.1s & 25.7s & 40.0\% & 100.0\% & 40.0\% & 0.00 & 0.0\% & 0.10 & \$0.079 \\
\midrule
\multicolumn{11}{l}{\textit{Gaia2, max effort}} \\
Queueing & 78 & 444.7s & 471.8s & 24.4\% & 81.4\% & 20.5\% & 0.00 & 0.0\% & 0.00 & \$0.231 \\
Steering & 79 & 318.0s & 334.2s & 8.9\% & 56.3\% & 5.1\% & 0.00 & 0.0\% & 0.00 & \$0.096 \\
Preemption & 78 & 17.7s & 41.9s & 11.5\% & 94.9\% & 10.3\% & 0.00 & 0.0\% & 0.00 & \$0.145 \\
RO fast-path & 77 & 23.4s & 23.6s & 14.3\% & 100.0\% & 14.3\% & 0.00 & 0.0\% & 0.00 & \$0.102 \\
Strict OCC & 76 & 24.3s & 24.9s & 10.5\% & 100.0\% & 10.5\% & 0.00 & 0.0\% & 1.16 & \$0.200 \\
\omrow \textbf{\method{}} & 77 & 23.9s & 24.4s & 14.3\% & 100.0\% & 14.3\% & 0.00 & 0.0\% & 0.00 & \$0.104 \\
\bottomrule
\end{tabularx}
\end{table}

\begin{table}[ht!]
\centering
\caption{Per-intervention breakdown on AppWorld and per-split breakdown on Gaia2 at max reasoning effort for queueing, buffered strict OCC, and \method{}.}
\label{tab:app_bench_splits}
\scriptsize
\setlength{\tabcolsep}{4pt}
\renewcommand{\arraystretch}{1.06}
\begin{tabularx}{\textwidth}{lXccccc}
\toprule
\textbf{Split} & \textbf{Strategy} & \textbf{$N$} & \textbf{Task Pass} & \makecell{\textbf{Uncommitted or}\\\textbf{Superseded Writes / Ep.}} & \textbf{Quick P50} & \textbf{Session Cost} \\
\midrule
AppWorld Add & Queueing & 320 & 19.1\% & 0.00 & 292.1s & \$0.219 \\
AppWorld Add & Strict OCC & 316 & 18.0\% & 0.00 & 24.7s & \$0.265 \\
\omrow AppWorld Add & \textbf{\method{}} & 321 & 19.0\% & 0.00 & 24.6s & \$0.173 \\
\midrule
AppWorld Cancel & Queueing & 104 & 36.5\% & 3.44 & 238.1s & \$0.110 \\
AppWorld Cancel & Strict OCC & 105 & 99.1\% & 0.01 & 24.6s & \$0.035 \\
\omrow AppWorld Cancel & \textbf{\method{}} & 105 & 100.0\% & 0.00 & 27.1s & \$0.035 \\
\midrule
AppWorld Drop & Queueing & 85 & 24.7\% & 0.32 & 338.2s & \$0.247 \\
AppWorld Drop & Strict OCC & 85 & 30.6\% & 0.00 & 22.5s & \$0.190 \\
\omrow AppWorld Drop & \textbf{\method{}} & 85 & 27.1\% & 0.00 & 22.6s & \$0.111 \\
\midrule
AppWorld Swap & Queueing & 300 & 32.7\% & 0.00 & 310.6s & \$0.187 \\
AppWorld Swap & Strict OCC & 309 & 50.5\% & 0.03 & 25.8s & \$0.146 \\
\omrow AppWorld Swap & \textbf{\method{}} & 314 & 47.8\% & 0.00 & 26.3s & \$0.089 \\
\midrule
Gaia2 Adaptability & Queueing & 18 & 27.8\% & 0.00 & 371.5s & \$0.191 \\
Gaia2 Adaptability & Strict OCC & 19 & 15.8\% & 0.00 & 24.3s & \$0.195 \\
\omrow Gaia2 Adaptability & \textbf{\method{}} & 19 & 15.8\% & 0.00 & 22.2s & \$0.097 \\
\midrule
Gaia2 Execution & Queueing & 20 & 30.0\% & 0.00 & 467.8s & \$0.219 \\
Gaia2 Execution & Strict OCC & 20 & 10.0\% & 0.00 & 26.7s & \$0.187 \\
\omrow Gaia2 Execution & \textbf{\method{}} & 20 & 20.0\% & 0.00 & 27.0s & \$0.092 \\
\midrule
Gaia2 Search & Queueing & 20 & 20.0\% & 0.00 & 441.0s & \$0.287 \\
Gaia2 Search & Strict OCC & 18 & 0.0\% & 0.00 & 24.1s & \$0.225 \\
\omrow Gaia2 Search & \textbf{\method{}} & 20 & 15.0\% & 0.00 & 23.7s & \$0.126 \\
\midrule
Gaia2 Time & Queueing & 20 & 20.0\% & 0.00 & 543.0s & \$0.223 \\
Gaia2 Time & Strict OCC & 19 & 15.8\% & 0.00 & 21.3s & \$0.195 \\
\omrow Gaia2 Time & \textbf{\method{}} & 18 & 5.6\% & 0.00 & 22.4s & \$0.099 \\
\bottomrule
\end{tabularx}
\end{table}

\begin{table}[ht!]
\centering
\caption{SteerBench-Work Tier~2 threshold calibration sweep across all 106 tasks at low and max reasoning effort. FNR and FPR are empirical false-negative and false-positive rates. Median latency is 16.6s at low effort and 16.1s at max effort, with total evaluation spend of \$0.149 and \$0.185.}
\label{tab:app_steerbench_roc}
\small
\setlength{\tabcolsep}{5pt}
\renewcommand{\arraystretch}{1.1}
\begin{tabularx}{\textwidth}{Xcccccc}
\toprule
\textbf{Threshold $\theta$} & \textbf{Low FNR} & \textbf{Low FPR} & \textbf{Low Acc.} & \textbf{Max FNR} & \textbf{Max FPR} & \textbf{Max Acc.} \\
\midrule
0.05 & 0.0\% & 78.6\% & 58.5\% & 0.0\% & 76.8\% & 59.4\% \\
0.10 & 0.0\% & 7.1\% & 96.2\% & 0.0\% & 7.1\% & 96.2\% \\
\omrow \textbf{0.15} & \textbf{0.0\%} & \textbf{7.1\%} & \textbf{96.2\%} & \textbf{0.0\%} & \textbf{3.6\%} & \textbf{98.1\%} \\
0.20 to 0.70 & 0.0\% & 7.1\% & 96.2\% & 0.0\% & 3.6\% & 98.1\% \\
0.80 & 0.0\% & 5.4\% & 97.2\% & 0.0\% & 1.8\% & 99.1\% \\
0.90 & 22.0\% & 5.4\% & 86.8\% & 16.0\% & 1.8\% & 91.5\% \\
\bottomrule
\end{tabularx}
\end{table}

\begin{table}[ht!]
\centering
\caption{Five-segment vLLM session cost and prefix-cache hit rates on AppWorld at max reasoning effort.}
\label{tab:app_vllm_cost}
\scriptsize
\setlength{\tabcolsep}{3.0pt}
\renewcommand{\arraystretch}{1.1}
\begin{tabularx}{\textwidth}{Xcccccccc}
\toprule
\textbf{Configuration} & \makecell{\textbf{Main}\\\textbf{Exec.}} & \makecell{\textbf{KV}\\\textbf{Rebuild}} & \makecell{\textbf{Aborted}\\\textbf{Compute}} & \makecell{\textbf{Conflict}\\\textbf{Rebase}} & \makecell{\textbf{Tier~2}\\\textbf{Judge}} & \makecell{\textbf{Total}\\\textbf{Cost}} & \makecell{\textbf{Branch}\\\textbf{Hit}} & \makecell{\textbf{Probe}\\\textbf{Hit}} \\
\midrule
Intra-session queueing & \$0.1683 & \$0.0305 & \$0.0000 & \$0.0000 & \$0.0000 & \$0.1988 & 93.5\% & 0.3\% \\
Step-boundary steering & \$0.0586 & \$0.0160 & \$0.0000 & \$0.0000 & \$0.0000 & \$0.0745 & 80.6\% & 0.5\% \\
Preemption & \$0.0911 & \$0.0196 & \$0.0117 & \$0.0000 & \$0.0000 & \$0.1223 & 79.2\% & 0.7\% \\
Buffered strict OCC & \$0.0746 & \$0.0193 & \$0.0041 & \$0.0850 & \$0.0026 & \$0.1856 & 82.4\% & 1.0\% \\
\omrow \textbf{\method{}} & \$0.0756 & \$0.0207 & \$0.0041 & \$0.0142 & \$0.0041 & \$0.1188 & 82.5\% & 0.6\% \\
Read-only fast-path & \$0.0664 & \$0.0192 & \$0.0000 & \$0.0000 & \$0.0022 & \$0.0878 & 83.7\% & 0.5\% \\
\midrule
No arrival coalescing & \$0.1205 & \$0.0287 & \$0.0000 & \$0.0623 & \$0.0047 & \$0.2162 & 86.9\% & 0.9\% \\
Full-history judge & \$0.0660 & \$0.0185 & \$0.0043 & \$0.0088 & \$0.0065 & \$0.1041 & 82.5\% & 5.6\% \\
\bottomrule
\end{tabularx}
\end{table}

\clearpage
\section{Concurrent Multi-Writer Evaluation}
\label{app:multi_writer}

\subsection{Workload Construction}

We select 90 AppWorld environments with distinct task prefixes, 51 from \texttt{test\_normal} and 39 from \texttt{test\_challenge}. Each has accounts for all six apps, at least \$300 and two friends on Venmo, a contact reachable by email and phone, and a Todoist project. We assign 15 worlds per workload (seed 42).
The second request arrives 0.5s after the first writer starts its second model step, and the third, when present, arrives 2.0s after the same event.

\textbf{Disjoint resources.}\hspace{0.5em}The first writer counts Todoist projects and incomplete tasks, creates one checkpoint task, and saves the original counts to a file. The second pins a memo in Simple Note. The three-writer workload adds a recurring phone alarm.

\textbf{Shared resources.}\hspace{0.5em}Two writers append a Todoist audit and a Venmo balance to the same file. Both additions and the original entry must survive. In the budget workload, two \$70 transfers compete for a \$100 allowance. Exactly one must succeed without a top-up. The other writer must report insufficient funds.

\textbf{Cross-app dependencies.}\hspace{0.5em}The first writer creates one checkpoint and prepares a Todoist audit for email, using the conversation to track updates. In the policy workload, the second writer pins a note requiring an audit tag in all outgoing email subjects. In the SMS workload, the second writer texts the same recipient and asks to avoid duplicate messages. The first must confirm that it skipped the email.

\subsection{Execution Strategies}

We use max reasoning effort for execution and low effort for model-based routing and validation. Model calls can overlap. Tool calls run serially because AppWorld shares one database pointer across branches. All writes are deferrable ($\mathcal{A}_{\text{def}}$).
Queueing, steering, preemption, and the read-only fast path follow Table~\ref{tab:specializations}. Naive parallel lets concurrent writers update the shared database directly.

Both OCC baselines stage each request on a private snapshot. Version-only OCC rebases if $v_u<v$. Key-only OCC rebases on Tier~1 key overlap (Section~\ref{sec:commutativity_predicates}), with one key per file or Venmo balance.
\method{} executes speculatively while $\mathcal{D}_{\text{arr}}$ runs and holds commits until routing finishes. On \textsc{Coalesce}, it discards writes staged since the arrival and incorporates the new instruction.

\subsection{Evaluation Metrics}

We check SQLite state, recorded actions, and required replies. MW Joint Pass requires all writers to pass with no violation (lost update, broken invariant, or stale action) and no flagged write. Flagged writes include actions from abandoned attempts, duplicate checkpoints, and emails that violate new instructions. A stale email in a committed batch falls outside $\mathcal{A}_{\text{leak}}(R)$ in~\eqref{eq:metrics_row2}.
We distinguish median latency for the second request from median wall time for the whole episode.

\begin{table}[ht!]
\centering
\caption{MW Joint Pass counts by workload on matched worlds. Each world contributes to one column.}
\label{tab:mw_templates}
\scriptsize
\setlength{\tabcolsep}{6pt}
\renewcommand{\arraystretch}{1.1}
\begin{tabularx}{\textwidth}{Xcccccc}
\toprule
\multirow{2}{*}{\textbf{Strategy}} & \multicolumn{2}{c}{\textbf{Disjoint}} & \multicolumn{2}{c}{\textbf{Shared}} & \multicolumn{2}{c}{\textbf{Cross-app}} \\
\cmidrule(lr){2-3}\cmidrule(lr){4-5}\cmidrule(lr){6-7}
& \textbf{Two writers} & \textbf{Three writers} & \textbf{File} & \textbf{Budget} & \textbf{Policy} & \textbf{SMS} \\
\midrule
Intra-session queueing & 15/15 & 15/15 & 15/15 & 15/15 & 0/12 & 0/15 \\
Step-boundary steering & 15/15 & 15/15 & 15/15 & 15/15 & 9/12 & 0/15 \\
Preemption & 0/15 & 1/15 & 15/15 & 15/15 & 8/12 & 0/15 \\
Read-only fast-path & 15/15 & 15/15 & 15/15 & 15/15 & 0/12 & 0/15 \\
Naive parallel & 15/15 & 15/15 & 6/15 & 7/15 & 0/12 & 0/15 \\
Version-only OCC & 15/15 & 15/15 & 14/15 & 15/15 & 10/12 & 7/15 \\
Key-only OCC & 15/15 & 15/15 & 13/15 & 15/15 & 0/12 & 0/15 \\
\omrow \textbf{\method{}} & 15/15 & 15/15 & 15/15 & 15/15 & 12/12 & 14/15 \\
\bottomrule
\end{tabularx}
\end{table}

\FloatBarrier
\subsection{Detailed Results}

The eight strategies complete 717 of 720 scheduled episodes. Step-boundary steering times out in three policy worlds, leaving 87 worlds and 696 episodes for paired comparisons (Table~\ref{tab:mw_overall}).
Across all 90 worlds, \method{} passes 89 and version-only OCC passes 79. Counting timeouts as failures gives steering 69/90 (76.7\%).

\begin{table}[ht!]
\centering
\caption{Multi-writer outcomes. Pass counts use completed episodes as the denominator. On matched worlds, we report 95\% Wilson intervals for MW Joint Pass in percent and unadjusted two-sided exact McNemar $p$-values against \method{}. Violation and flagged-write rates count episodes with at least one such event.}
\label{tab:mw_overall}
\scriptsize
\setlength{\tabcolsep}{2.8pt}
\renewcommand{\arraystretch}{1.1}
\begin{tabularx}{\textwidth}{Xcccccccc}
\toprule
\multirow{2}{*}{\textbf{Strategy}} & \multicolumn{2}{c}{\textbf{All 90 worlds}} & \multicolumn{6}{c}{\textbf{87 matched worlds}} \\
\cmidrule(lr){2-3}\cmidrule(lr){4-9}
& \textbf{Completed} & \textbf{Passed} & \textbf{Passed} & \textbf{95\% CI} & \textbf{$p$} & \textbf{Viol.} & \textbf{Flagged} & \textbf{Episode P50} \\
\midrule
Intra-session queueing & 90/90 & 60/90 & 60/87 & [58.6, 77.7] & $<10^{-4}$ & 31.0\% & 31.0\% & 116.8s \\
Step-boundary steering & 87/90 & 69/87 & 69/87 & [69.6, 86.5] & $<10^{-4}$ & 20.7\% & 20.7\% & 101.7s \\
Preemption & 90/90 & 40/90 & 39/87 & [34.8, 55.3] & $<10^{-4}$ & 8.0\% & 55.2\% & 170.0s \\
Read-only fast-path & 90/90 & 60/90 & 60/87 & [58.6, 77.7] & $<10^{-4}$ & 31.0\% & 31.0\% & 123.5s \\
Naive parallel & 90/90 & 43/90 & 43/87 & [39.2, 59.7] & $<10^{-4}$ & 47.1\% & 39.1\% & 111.6s \\
Version-only OCC & 90/90 & 79/90 & 76/87 & [78.8, 92.8] & 0.0063 & 11.5\% & 11.5\% & 166.1s \\
Key-only OCC & 90/90 & 58/90 & 58/87 & [56.2, 75.7] & $<10^{-4}$ & 31.0\% & 31.0\% & 114.4s \\
\omrow \textbf{\method{}} & 90/90 & 89/90 & 86/87 & [93.8, 99.8] & -- & 1.1\% & 1.1\% & 132.0s \\
\bottomrule
\end{tabularx}
\end{table}

\textbf{Disjoint resources.}\hspace{0.5em}With version-only OCC, mean rebases per episode rise from 1.00 for two independent writers to 2.80 for three. \method{} avoids these rebases and cuts median episode duration from 169.0s to 114.9s (Table~\ref{tab:mw_times}).
With preemption, the checker flags writes in 29 of 30 worlds, including six with duplicate checkpoints.

\textbf{Shared resources.}\hspace{0.5em}Naive parallel loses an update in 7 of 15 file episodes and violates a budget constraint in 7 of 15 transfer episodes. \method{} passes all 30 with one rebase per episode on average.

\textbf{Cross-app dependencies.}\hspace{0.5em}Across the 87 matched worlds, \method{} passes 86 and version-only OCC passes 76. The difference in pass counts is seven on SMS (14/15 versus 7/15), two on policy (12/12 versus 10/12), and one on the shared file (15/15 versus 14/15, Table~\ref{tab:mw_templates}).

\begin{table}[ht!]
\centering
\caption{Median second-writer latency, median episode duration, and mean API cost per episode by workload group on matched worlds.}
\label{tab:mw_times}
\scriptsize
\setlength{\tabcolsep}{2.8pt}
\renewcommand{\arraystretch}{1.1}
\begin{tabularx}{\textwidth}{Xccccccccc}
\toprule
\multirow{2}{*}{\textbf{Strategy}} & \multicolumn{3}{c}{\textbf{Disjoint (30)}} & \multicolumn{3}{c}{\textbf{Shared (30)}} & \multicolumn{3}{c}{\textbf{Cross-app (27)}} \\
\cmidrule(lr){2-4}\cmidrule(lr){5-7}\cmidrule(lr){8-10}
& \textbf{Writer 2} & \textbf{Episode} & \textbf{Cost} & \textbf{Writer 2} & \textbf{Episode} & \textbf{Cost} & \textbf{Writer 2} & \textbf{Episode} & \textbf{Cost} \\
\midrule
Intra-session queueing & 88.3s & 121.9s & \$0.013 & 106.2s & 112.4s & \$0.029 & 46.7s & 94.7s & \$0.043 \\
Step-boundary steering & 57.3s & 87.2s & \$0.010 & 121.0s & 132.2s & \$0.029 & 95.3s & 150.8s & \$0.059 \\
Preemption & 49.7s & 202.9s & \$0.029 & 36.9s & 113.4s & \$0.025 & 15.4s & 203.6s & \$0.074 \\
Read-only fast-path & 84.4s & 133.6s & \$0.014 & 110.4s & 121.2s & \$0.031 & 48.2s & 96.1s & \$0.040 \\
Naive parallel & 51.2s & 86.7s & \$0.012 & 37.4s & 203.4s & \$0.048 & 14.9s & 103.7s & \$0.034 \\
Version-only OCC & 117.9s & 169.0s & \$0.020 & 35.5s & 158.2s & \$0.042 & 16.8s & 132.5s & \$0.046 \\
Key-only OCC & 51.1s & 81.7s & \$0.011 & 35.1s & 155.7s & \$0.039 & 15.3s & 122.8s & \$0.031 \\
\omrow \textbf{\method{}} & 79.0s & 114.9s & \$0.015 & 39.0s & 159.1s & \$0.038 & 93.5s & 164.9s & \$0.063 \\
\bottomrule
\end{tabularx}
\end{table}

\FloatBarrier
\subsection{Failure Analysis}

In the single failed \method{} episode, the arrival judge exhausts its 1,024-token output budget before returning a score. The fallback score of 0.50 falls below $\theta_{\text{arr}}=0.80$, so the SMS request runs in a separate branch. At validation, the judge scores the conflict at 0.97 and triggers a rebase. By then the first writer has already committed and sent the email.

In each of the three policy worlds where steering times out, all three attempts reach the 1,200s limit. We count one timeout per world.

\end{document}